%% file: main.tex
\documentclass[11pt,a4paper]{article}
\usepackage[utf8]{inputenc}
\usepackage[T1]{fontenc}
\usepackage{lmodern}
\usepackage[margin=21mm]{geometry}
\usepackage{amsmath,amssymb,graphicx,microtype}
\usepackage{booktabs,longtable,tabularx,adjustbox,array,caption,fvextra,enumitem}
\usepackage[section]{placeins}
\usepackage[hidelinks]{hyperref}
\hypersetup{pdftitle={Moonwalk: Recursive Backward Suffix Grafting in a Frozen Visual World Model},pdfauthor={Zeev Hananis, Guy Nachshon, Gil Zorenstein}}
\setlist{topsep=4pt,itemsep=2pt,parsep=1pt}
\renewcommand{\arraystretch}{1.16}

\title{Moonwalk: Recursive Backward Suffix Grafting in a Frozen Visual World Model}
\author{
  Zeev Hananis \\ \texttt{zeev@ozlabs.ai} \and
  Guy Nachshon \\ \texttt{guy@ozlabs.ai} \and
  Gil Zorenstein \\ \texttt{gil@ozlabs.ai}
}
\date{}

\begin{document}
\maketitle

\begin{abstract}
\input{sections/abstract}
\end{abstract}
\input{sections/introduction}
\input{sections/related-work}
\input{sections/method}
\input{sections/protocol}
\input{sections/results}
\input{sections/mechanism}
\input{sections/limitations}
\input{sections/conclusion}
\input{sections/appendix}
\input{sections/references}
\end{document}

%% file: sections/abstract.tex
With a limited budget of model calls per MPC round, forward search in visual world models can miss the actions needed to reach a goal as the planning horizon grows. Searching backward from the goal can suggest how to finish, but prediction errors accumulate over successive backward steps. We show that an imperfect backward predictor (20.12M parameters, trained offline within a 26.52M-parameter auxiliary stack alongside the frozen world model) can improve planning under a fixed call budget. \textbf{Moonwalk} grows a backward tree from the goal to propose short action suffixes and uses latent proximity to shortlist where to attach them in an independently grown forward tree. Within a verification budget, the frozen forward model replays the closest complete candidate joins from their attachment points, competing against the best forward-only branch.

Across frozen DINO-WM benchmarks (PushT, PointMaze, and Wall), Moonwalk achieves higher observed success than Forward RRT, KPIECE, and iCEM in 83 of 90 matched-budget, matched-prior comparisons (64 surviving within-family Holm--Bonferroni correction, one significant loss; all intervals condition on one auxiliary training run per environment). On the independently generated Fresh120 PushT cohort, Moonwalk solves 69.4\% and 70.3\% of trials at 256 calls/round under the state and goal-conditioned priors, matching the 69.2\% and 69.7\% achieved by the strongest corresponding forward baselines at 1,250 calls (range 54.7\%--69.7\% across all six forward arms). On the PushT 200 development cohort, goal-conditioned KPIECE leads at 256 calls (34.5\% vs. 28.2\%) before plateauing near 43.5\%, while goal-conditioned Moonwalk climbs to 57.0\% at 1,250 calls.

On PushT, probe-based open-loop backward validity declines with depth, yet conditional on Moonwalk's shortlisted suffixes, replacing backward-guided attachment with random same-depth or goal-only host selection reduces success by 6.7 and 13.7 percentage points, respectively (shuffling pairings within the shortlist changes success by 0.8 points). In a separate default-cost ablation, forward replay with a fallback improves success by 7.3 points over choosing the closest latent pair. These results suggest that approximate backward predictions appear to help by narrowing down where to try goal-reaching actions, while forward replay evaluates the resulting plans.

%% file: sections/introduction.tex
\section{Introduction}

Visual world models predict future latent representations directly from RGB images and proprioception, supporting online planning and model-based control from pixels (Hafner et al., 2019; 2020); in particular, goal-reaching visual world models such as DINO-WM (Zhou et al., 2025) enable reward-free, zero-shot model-predictive control (MPC) without task-specific reward shaping or online reinforcement learning. In practice, test-time shooting optimizers such as the Cross-Entropy Method (CEM), colored-noise improved CEM (iCEM; Pinneri et al., 2020), and Model Predictive Path Integral control (MPPI; Williams et al., 2017) require large sample budgets on contact-rich manipulation tasks. For example, Gao et al. (2026) report 21/50 PushT successes for CEM at 2,500 model evaluations per replan versus 46/50 at 45,000. Under tighter budgets of 256--1,250 predictor calls per round, sampling-based latent tree planners such as batched Rapidly-exploring Random Trees (RRT) and Kinodynamic Planning by Interior-Exterior Cell Exploration (KPIECE; Gao et al., 2026) and learned action-proposal tree search (Khorrambakht et al., 2025) improve sample efficiency, yet forward-only search can still struggle on contact-rich manipulation tasks requiring multi-step repositioning.

Bidirectional tree search is a classical planning strategy (Kuffner \& LaValle, 2000; LaValle \& Kuffner, 2001). In a visual world model, the goal-side tree has to work with approximate predictions of predecessor states. We ask whether spending some of a fixed call budget on those predictions improves planning when the backward model proposes how and where to finish, and the frozen forward model evaluates the proposed actions. Turning this idea into a reliable visual planner faces three obstacles:
\begin{enumerate}
\item \textbf{Non-invertibility and rollout drift:} Forward contact dynamics are many-to-one, inducing a one-to-many predecessor relation in which multi-step backward rollouts accumulate prediction error quickly (\S{}6.2).
\item \textbf{Zero-sum budget trade-off:} Under a fixed predictor call budget, every call spent expanding or verifying a backward tree subtracts directly from forward tree exploration.
\item \textbf{Simpler offline alternatives:} Any auxiliary network trained on offline trajectories must justify itself against simpler non-backward uses of the exact same data. In particular, one can upgrade a \textit{state-conditioned} action prior (conditioning on the current latent state and previous action without explicit goal conditioning) to a \textit{goal-conditioned (GC)} forward prior (additionally conditioning on the goal latent $z_g$), predict a multi-step suffix directly without recursive backward rollouts, learn a latent temporal-distance cost-to-go critic (Park et al., 2023), or append a closed-loop GC policy finisher.
\end{enumerate}

We introduce \textbf{Moonwalk}, a bidirectional latent tree planner for a frozen visual world model built around an asymmetric separation of proposal and evaluation. Even though probe-based open-loop backward validity declines quickly with depth (82.6\% at 1 step vs. 30.6\% at 5 steps, \S{}6.2), the backward tree does not need to be exact. It serves as a proposal mechanism that supplies short goal-reaching action suffixes together with rough attachment states. Proximity in a shared low-dimensional descriptor space generates candidate joins between independent forward and backward trees (pairing a forward \textit{host} node with a backward suffix), and re-rolling complete shortlisted suffixes that fit within a verification budget through the frozen forward predictor scores those action sequences from the actual forward-tree history. Keeping the best standalone forward branch as a fallback ensures that the chosen plan's predicted pre-polish terminal score is never worse than Moonwalk's own forward tree.

We evaluate Moonwalk across all three continuous-control environments with publicly released DINO-WM goal-reaching checkpoints (PushT, PointMaze, and Wall, excluding deformable-object tasks without released checkpoints) while keeping the released encoder and forward predictor frozen (reporting margins in percentage points, pp). The remainder of the paper introduces our method (\S{}3) and answers four empirical questions (Q1--Q4 across \S{}5--\S{}6), corresponding to four contributions:
\begin{enumerate}
\item \textbf{Planner design (Moonwalk, \S{}3):} A four-phase bidirectional tree planner that separates backward proposal from forward evaluation: an independent backward tree filters attachment states and proposes short action suffixes, while the frozen forward predictor alone verifies and scores each joined plan against a standalone forward fallback under finite-horizon caps. At 500 calls, it runs slightly faster than Forward RRT on an idle A100 GPU (1.25 vs. 1.34--1.35 s/round).
\item \textbf{Primary 4 $\times$ 2 evaluation (\S{}5, Q1):} \textit{Does backward suffix grafting beat standard forward planners (Forward RRT, KPIECE, iCEM) across environments, budgets, and horizons?} Crossing 4 planner families with 2 action priors across 15 settings (41,920 unique paired planner evaluations across 5,240 matched 8-arm sets; see \S{}4.2), Moonwalk achieves higher observed success in 44/45 state-prior and 39/45 GC-prior comparisons (64/90 surviving within-family $m = 15$ Holm--Bonferroni correction, with one Holm-significant loss on the PushT 200 development cohort at 256 calls; 24/24 higher observed and 22/24 Holm-significant at 750--1,250 calls).
\item \textbf{Non-backward controls (\S{}6.1, Q2):} \textit{Can the simpler non-backward alternatives we implemented from the same offline data replace backward search?} At default cost ($\alpha = 1.0$), Direct Suffix (27.0\%) and GC Finisher (26.3\%) achieve similar observed success to state-prior Forward RRT (26.7\%), while the critic-equipped planner (15.7\%) and standalone GC policy (5.7\%) perform worse than their respective search-based references; all four small-MLP controls (3.5M--4.1M parameters) trail Moonwalk (41.0\%) by 14.0--35.3 pp. Against the goal-conditioned forward prior under the primary protocol ($\alpha = 0.1$), Moonwalk + GC's margin over Forward RRT + GC is robust on Fresh120 (+9.2 to +14.7 pp, all Holm-significant) and budget-dependent on PushT 200 (-0.5, +1.8, +5.0, and +9.2 pp across 256--1,250 calls, Holm-significant at 1,250 calls). On PushT 200, state-prior Moonwalk trails Forward RRT + GC by 1.8 pp at 256 calls (26.8\% vs. 28.7\%) and leads by 1.2--2.7 pp at 500--1,250 calls, with no Holm-significant cross-prior differences.
\item \textbf{Mechanistic and engineering analysis (\S{}6.2--6.3, Q3--Q4):} \textit{Which components contribute to Moonwalk's gains (Q3), and what engineering choices matter in practice (Q4)?} Controlled ablations quantify backward-state host selection (+6.7 pp over random same-depth hosts, +13.7 pp over goal-only host ranking, conditional on Moonwalk's shortlisted suffixes), frozen-forward verification with fallback (+7.3 pp at default cost), diminishing returns beyond 3 backward steps at 500 calls, and the finite-horizon MPC boundary condition (88.0\% to 98.0\% on Wall at 500 calls).
\end{enumerate}

%% file: sections/related-work.tex
\section{Related Work}

\textbf{Visual World Models and Online Trajectory Optimization.} Learned latent dynamics models, including PlaNet (Hafner et al., 2019), Dreamer (Hafner et al., 2020), MuZero (Schrittwieser et al., 2020), TD-MPC2 (Hansen et al., 2024), and DINO-WM (Zhou et al., 2025), enable model-based control directly from pixel observations. DINO-WM freezes a pretrained DINOv2 encoder (Oquab et al., 2024) and trains a Vision Transformer (ViT) latent predictor over spatial patches and proprioception, releasing checkpoints for PushT, PointMaze, and Wall. Online shooting optimizers such as CEM, colored-noise iCEM (Pinneri et al., 2020), and MPPI (Williams et al., 2017) often pair with learned terminal value functions (Hansen et al., 2024) or goal-conditioned temporal-distance critics (Park et al., 2023) to overcome myopic horizons, while generative trajectory models such as Diffuser (Janner et al., 2022) inpaint full trajectories. A complementary line of work eliminates test-time search altogether by jointly training specialized representations; for example, INTACT (Sun et al., 2026) learns an isomorphic intent-to-action latent space during world-model training to map visual goals directly to action plans. In contrast, Moonwalk targets test-time planning on a frozen off-the-shelf world model without modifying the visual encoder or forward predictor, and we compare directly against search-free GC policies, learned temporal-distance critics, direct multi-step suffix generators, and CEM/iCEM equipped with learned action priors trained on the same offline data.

\textbf{Latent Tree Search.} Geometric bidirectional planners such as RRT-Connect (Kuffner \& LaValle, 2000) solve collision-free path planning without differential constraints, while bidirectional kinodynamic RRT (LaValle \& Kuffner, 2001) handles differential constraints and notes reintegrating trajectory segments to address connection gaps; Nayak \& Otte (2022) similarly avoid two-point boundary-value solvers by using the reverse tree as guidance. Other continuous sampling-based planners such as KPIECE (\c{S}ucan \& Kavraki, 2009) and neural samplers like MPNet (Qureshi et al., 2021) balance exploration and goal guidance. Recently, Gao et al. (2026) demonstrated batched GPU forward latent RRT and KPIECE with short CEM local polishing on frozen DINO-WM, and WorldPlanner (Khorrambakht et al., 2025) combined learned action proposals with visual tree search. We reimplement Gao et al.'s batched forward RRT, KPIECE, and local prefix polishing under identical latent representations, descriptors, scoring operations, and learned priors as our forward baselines and polishing step.

\textbf{Backward Dynamics and Bidirectional Planning.} Classical perimeter search (Dillenburg \& Nelson, 1994) expands a breadth-first frontier around the goal in graph search to guide forward search, and reverse rollouts from the goal have been used for reverse curriculum learning (Florensa et al., 2017). Learned backward models and reverse rollouts have also been applied to recall traces and low-dimensional MDPs (Edwards et al., 2018; Goyal et al., 2019; Lai et al., 2020; Wang et al., 2021), goal-conditioned policy learning (H\"oftmann et al., 2023), and latent-space backward planning for policy supervision (LBP; Liu et al., 2025). Unlike LBP, which predicts latent subgoals to guide policy action extraction, and unlike deterministic kinodynamic reverse trees (Nayak \& Otte, 2022) or discrete perimeter search, Moonwalk grows a learned backward tree in frozen visual latent space and scores grafted action suffixes by replaying them forward from forward-tree histories under a fixed call budget. Concurrently, FoBA (Zhao et al., 2026) shares several core ingredients with Moonwalk: in frozen hierarchical JEPA world models, it predicts a one-step low-level predecessor latent and final action, matches forward prefixes against predecessor latents, shortlists candidate splices while retaining forward candidates, and evaluates plans with the frozen world model alongside a learned temporal-distance reachability head. Moonwalk differs from FoBA by growing an online recursive action-conditioned backward tree that produces variable-length multi-step suffixes (our internal $D_{\text{bwd}} = 1$ depth control in \S{}6.2 isolates the one-step-anchor special case), scoring candidate joins directly via frozen-forward replay without a learned reachability head on non-hierarchical DINO-WM patch latents, and evaluating the sensitivity of planning success to backward-guided host selection and within-shortlist host--suffix permutation. Finally, Preplay (Jin et al., 2026) pairs an inverse dynamics model with a frozen-world-model feasibility test to stitch offline training trajectories into a transition graph for shortest-path planning; in contrast, Moonwalk constructs both search trees independently online at test time without relying on a pre-built offline state graph.

%% file: sections/method.tex
\section{Method: Moonwalk}

\textbf{Overview.} Every planning round, Moonwalk splits its fixed call budget into four sequential phases (Figure 1). First, it grows a small backward tree from the goal latent $z_g$ using a learned backward predictor $g_\theta$ to discover short, goal-reaching action suffixes. Second, it grows an independent forward tree from the current state $z_0$ using the frozen forward predictor $f_\phi$. Third, it pairs nearby forward and backward nodes in a compact shared descriptor space and verifies complete shortlisted suffixes that fit within the remaining verification budget by re-rolling them forward through $f_\phi$ from the forward node's history, competing against the best standalone forward branch. Finally, it locally refines the winning plan's first 5 action blocks with CEM while holding any longer tail fixed. The subsections below specify the latent representation (\S{}3.1), auxiliary networks (\S{}3.2), planning loop and call accounting (\S{}3.3), and wall-clock latency (\S{}3.4).

\par\medskip\noindent\begin{minipage}{\linewidth}
\captionsetup{type=figure}
\centering
\includegraphics[width=\textwidth]{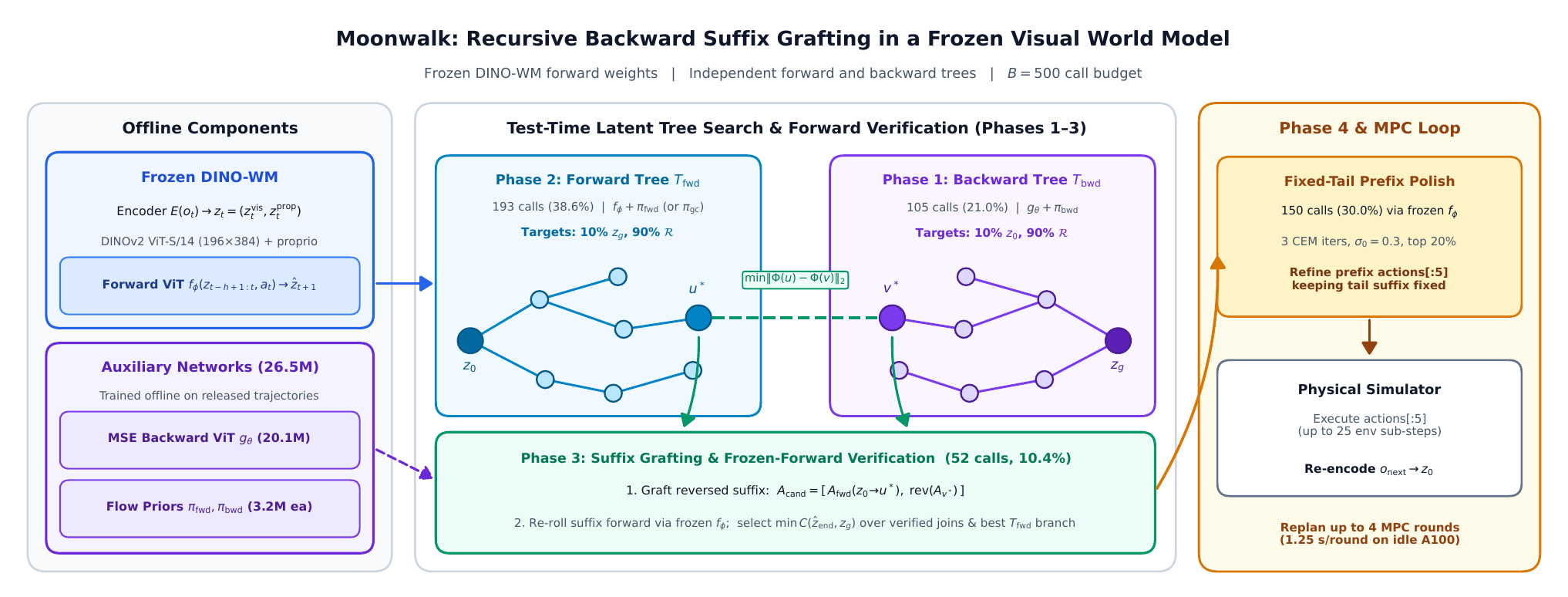}
\caption{Overview of Moonwalk (illustrated with the 4-round PushT setup). Left: frozen DINO-WM encoder and forward ViT alongside offline auxiliary networks (26.52M trainable parameters in total; 20.12M for $g_\theta$). Center: independent backward tree $T_{\text{bwd}}$ (105 calls) and forward tree $T_{\text{fwd}}$ (193 calls), followed by nearest-descriptor suffix grafting and frozen-forward verification (52 calls). Right: fixed-tail prefix CEM polish (150 calls) and closed-loop MPC execution in the simulator (1.25 s/round on an idle A100).}
\end{minipage}\par\medskip

\subsection{Frozen Visual Latent Space and Finite-Horizon MPC}

At each macro step $t$, an RGB observation $I_t \in \mathbb{R}^{224 \times 224 \times 3}$ (resized internally by DINO-WM to $196 \times 196$ to match the $14 \times 14$ decoder patch grid) and proprioceptive vector $p_t \in \mathbb{R}^{d_p}$ are encoded by frozen DINOv2 ViT-S/14 ($E$) and DINO-WM's frozen proprioceptive encoder into latent state $z_t = (z_t^{\text{vis}}, z_t^{\text{prop}})$, with visual patch tokens $z_t^{\text{vis}} \in \mathbb{R}^{P \times d_v}$ ($P = 14 \times 14 = 196, d_v = 384$) and encoded proprioception $z_t^{\text{prop}} \in \mathbb{R}^{d_p'}$. Inside the ViT predictor, $z_t^{\text{prop}}$ is broadcast and concatenated onto every spatial patch token (contributing $d_p^{\text{rep}} = d_p'$ channels per patch) to form the state-only frame tokens $z_t^{\text{cat}} \in \mathbb{R}^{P \times (d_v + d_p^{\text{rep}})}$, while the encoded macro action block $a_t = (u_{t,1}, \dots, u_{t,\text{fs}}) \in \mathbb{R}^{d_a \cdot \text{fs}}$ ($\text{fs} = 5$ simulator sub-steps in chronological order) is appended as conditioning on the predictor input tokens (the prediction target remains state-only $z^{\text{cat}}$). Across all three environments, actions are relative displacements or motor impulses rather than absolute goal coordinates (exact simulator parameterizations appear in Appendix Table B.1), so transferring a backward suffix to a mismatched attachment state cannot succeed trivially by commanding an absolute target. The frozen forward ViT predictor $f_\phi$ maps a FIFO window of $h = \min(t + 1, H_{\text{hist}})$ recent latent frames ($H_{\text{hist}} = 3$ on PushT and PointMaze; $H_{\text{hist}} = 1$ on Wall), each paired with its corresponding historical macro action (and $a_t$ on the latest frame), to $\hat{z}_{t+1} = f_\phi(z_{t-h+1:t}, a_{t-h+1:t})$, abbreviated $f_\phi(z_{t-h+1:t}, a_t)$ below.

Both search trees share a low-dimensional Johnson--Lindenstrauss descriptor $\Phi(z) \in \mathbb{R}^{128 + d_p'}$ (used solely for nearest-neighbor lookup and target sampling, with fixed proprioceptive descriptor weight $\alpha_{\text{descriptor}} = 1.0$) and score candidate terminal latents via full-latent MSE:

\[
C(z, z_g) = \frac{1}{P d_v}\left\lVert z^{\text{vis}} - z_g^{\text{vis}} \right\rVert_F^2 + \alpha \frac{1}{d_p'}\left\lVert z^{\text{prop}} - z_g^{\text{prop}} \right\rVert_2^2,
\]

where $\alpha \equiv \alpha_{\text{cost}} \ge 0$ weights proprioceptive relative to visual terminal error ($\alpha = 1.0$ in navigation; tuned $\alpha = 0.1$ on PushT in the primary evaluation, selected on the PushT 200 development sweep in \S{}6.2 / Table C.2 where lowering $\alpha$ from 1.0 to 0.1 raises Forward RRT by +7.8 pp while leaving Moonwalk essentially unchanged). Descriptor distance ranks candidate attachments between the two trees. On PushT, the attachment ablations in \S{}6.2 show that this ranking helps identify where to try a given suffix. The diagnostics in \S{}\S{}6.1--6.2 compare terminal latent costs with physical goal error. Whether descriptor distance between two candidate nodes tracks their physical separation or pose difference at the join remains unmeasured. Full executed definitions of all latent objects appear in Appendix Table B.1.

\textbf{Finite-Horizon Receding-Horizon Boundary Condition.} In an $R$-round MPC episode executing up to 5 macro action blocks per round, at round $r \in \{1, \dots, R\}$ only $5(R - r + 1)$ blocks remain before termination. To prevent any planner from scoring unexecutable tail actions beyond episode termination, all planners share the identical effective planning horizon cap:

\[
H_{\text{eff}}(r) = \min\!\big(10,\; 5(R - r + 1)\big).
\]

Rounds $1, \dots, R-1$ therefore allow plans up to 10 blocks (preserving non-monotonic multi-step maneuvers such as circling behind a block in PushT), while the final round $R$ restricts candidate plans to the 5 blocks that can actually execute. We analyze the impact of omitting this boundary condition in \S{}6.3.

\subsection{Backward Latent Dynamics and Action Priors}

\textbf{Deterministic MSE Backward Predictor.} Given offline trajectory windows $(z_{t:t+3}, a_{t:t+3})$ reversed in macro-step order (while preserving intra-block chronological sub-step order), we train a separate auxiliary ViT predictor $g_\theta$ (20.12M parameters, initialized from $f_\phi$, leaving the released forward predictor $f_\phi$ completely frozen during planning) by minimizing unweighted MSE over concatenated visual and proprioceptive tokens:

\[
\mathcal{L}_{\text{bwd}}(\theta) = \mathbb{E}\!\left[\frac{1}{P(d_v + d_p^{\text{rep}})}\left\lVert \hat{z}_t^{\text{cat}} - z_t^{\text{cat}} \right\rVert_F^2\right], \qquad \hat{z}_t = g_\theta(z_{t+1:t+h}, a_t).
\]

On PointMaze, Wall, and PushT replication Bundles 1--2 (Figure 7C), $g_\theta$ is trained with $\mathcal{L}_{\text{bwd}}$ alone (3,000 steps); the primary PushT checkpoint was retained from an earlier bidirectional training run that added an equal-weight forward regularizer ($\frac{1}{2}\mathcal{L}_{\text{fwd}} + \frac{1}{2}\mathcal{L}_{\text{bwd}}$, 5,000 steps), though at test time only its backward view is queried and all forward expansions, verifications, and CEM rollouts use the frozen predictor $f_\phi$ (Appendix Table C.4 shows that querying $g_\theta$'s auxiliary forward view degrades CEM and navigation planning; full training details appear in Appendix Table B.1).

\textbf{Action Priors.} Tree expansion draws candidate action blocks from lightweight conditional rectified-flow multilayer perceptrons (MLPs; Liu et al., 2023; width 512, 10 Euler steps). Each prior pools the 196 visual patches via 4 learned attention queries ($4\times 128$) concatenated with the mean-pooled visual token (384), proprioception, the previous action block, and a binary previous-action indicator flag (set to 0 with a zeroed action vector at both tree roots). Default Moonwalk uses state-conditioned forward and backward priors $\pi_{\text{fwd}}(a_t \mid z_t, a_{t-1})$ and $\pi_{\text{bwd}}(a_t \mid z_{t+1}, a_{t+1})$ (3.20M parameters each, trained for 10,000 steps; at the backward root $z_g$, $\pi_{\text{bwd}}$ conditions on the goal latent). To compare under an identical goal-conditioned forward prior, Moonwalk + GC replaces $\pi_{\text{fwd}}$ with the exact same goal-conditioned prior $\pi_{\text{gc}}(a_t \mid z_t, z_g, a_{t-1})$ (3.66M parameters, trained for 20,000 steps in the primary suite) used by Forward RRT + GC, keeping $\pi_{\text{bwd}}$ unchanged.

\subsection{Four-Phase Planning Loop and Budget Allocation}

Moonwalk grows its backward and forward trees independently, with zero probability of steering forward target sampling toward backward-tree nodes ($p_{\text{back}} = 0$). Section 6.2 provides directional evidence for this choice: independent trees achieve higher observed success than 50\% one-way attraction with grafting on PushT 200 (41.0\% vs. 36.5\%, +4.5 pp, raw $p = 0.014$, Holm $p = 0.080$). Algorithm 1 specifies the complete four-phase loop illustrated in Figure 1.

\vspace{\baselineskip}
\noindent\begin{minipage}{\linewidth}
\begin{Verbatim}[breaklines=true,breakanywhere=true,fontsize=\footnotesize]
Algorithm 1: Moonwalk - Recursive Backward Suffix Grafting (shown for B = 500 calls/round)
Input: z_0, z_g, frozen f_phi, backward g_theta, priors (pi_fwd or pi_gc, pi_bwd), shared descriptor Phi,
       offline reference descriptor set R_ref, round r of R -> H_eff = min(10, 5*(R - r + 1)),
       depth caps D_fwd = min(5, H_eff), D_bwd = min(5, H_eff)
1. T_bwd <- {root(z_g, h=1, depth=0)};   T_fwd <- {root(z_0, h=1, depth=0)}
2. Phase 1 - Backward Expansion (B_bwd = 105 calls; batch size b = 32):
   Sample targets in Phi-space (10% z_0, 90% R_ref); expand nearest T_bwd nodes (depth < D_bwd)
   with a ~ pi_bwd(. | z_node, a_prev) via z_prev = g_theta(hist, a).
   Each node v stores the backward action chain A_v = (a_1, ..., a_d) collected from z_g to v.
3. Phase 2 - Forward Expansion (B_fwd = 193 calls; batch size b = 32):
   Sample targets in Phi-space (10% z_g, 90% R_ref); expand nearest T_fwd nodes (depth < D_fwd)
   with a ~ pi_fwd(. | z_node, a_prev) [or pi_gc(. | z_node, z_g, a_prev)] via z_next = f_phi(hist, a).
4. Phase 3 - Suffix Grafting & Frozen-Forward Verification (B_ver = 52 calls; shortlist k_top = 64):
   Rank feasible joins (u in T_fwd, v in T_bwd) with depth(u) + depth(v) <= H_eff and depth(v) >= 1
   by ||Phi(z_u) - Phi(z_v)||_2 and keep top k_top = 64 pairs. Scan ranked pairs: if depth(v) exceeds
   remaining B_ver, skip and continue to shorter pairs (no partial suffix is ever ranked); otherwise
   re-roll chronological suffix rev(A_v) = (a_d, ..., a_1) through frozen f_phi from hist(u). Select
   lowest terminal MSE C(z_end, z_g) across verified joins and standalone T_fwd branches (fallback),
   yielding candidate plan `actions` of length L (L = depth(u) + depth(v) for a join, or depth(u)).
5. Phase 4 - Fixed-Tail Prefix CEM Polish (B_pol = 150 calls; up to 3 iters, sigma0 = 0.3, elites = max(2, 20%)):
   Compute samples = B_pol // (iters * L); if samples < 4, skip polishing (0 calls) and keep the unpolished
   plan. Otherwise perturb the executed prefix actions[:min(L, 5)], replay the full joined sequence
   (varied prefix + fixed tail actions[5:]) through frozen f_phi, and score the final joined endpoint
   C(z_end, z_g). Every call of the fixed-tail replay is charged strictly against B_pol.
   Execute actions[:min(L, 5)] in the simulator, re-encode new observation, and replan.
\end{Verbatim}
\end{minipage}

\vspace{\baselineskip}
\textbf{How the Two Trees Meet: Suffix Grafting and Forward Verification.} Because the forward and backward trees grow independently in latent space, they rarely land on the exact same state. To connect them without introducing a latent discontinuity into the plan, Moonwalk ranks all feasible pairs $(u \in T_{\text{fwd}}, v \in T_{\text{bwd}})$ with $\text{depth}(u) + \text{depth}(v) \le H_{\text{eff}}$ by Euclidean distance in the shared descriptor space $\lVert \Phi(z_u) - \Phi(z_v) \rVert_2$, keeping the closest $k_{\text{top}} = 64$ pairs. Crucially, no backward-predicted latent state ever enters the selected trajectory: only the backward action chain $A_v = (a_1, \dots, a_d)$ (stored in reverse-time expansion order from $z_g$ to $v$) crosses the join in chronological order $\text{rev}(A_v) = (a_d, \dots, a_1)$, and it is re-rolled forward through the frozen predictor $f_\phi$ starting from the forward node's history $\text{hist}(u)$. Each verified join is scored by its resulting terminal MSE $C(\hat{z}_{\text{end}}, z_g)$ in direct competition with all standalone branches of $T_{\text{fwd}}$ (the forward fallback). Backward prediction errors can cause useful joins to be missed or spend verification calls on poor candidates. Forward replay evaluates each retained suffix from the forward node's predicted history, and its score remains subject to forward-model error.

\textbf{Budget Allocation and Call Accounting.} At every budget $B \in \{256, 500, 750, 1250\}$, both Moonwalk and Forward RRT reserve 30\% of calls for identical CEM polishing ($B_{\text{pol}}$) and 70\% for search ($B_{\text{search}} = B - B_{\text{pol}}$). Within $B_{\text{search}}$, Moonwalk allocates 30\% to backward expansion ($B_{\text{bwd}}$), 15\% to forward verification ($B_{\text{ver}}$, each rounded to the nearest integer using round-half-to-even), and the remaining 55\% to forward expansion ($B_{\text{fwd}}$). This yields 105 / 193 / 52 / 150 calls at $B = 500$ (averaging 25.1 verified joins in the Round-1 audit at $\alpha = 1.0$, and 26.5 verified joins/round across full 4-round PushT 200 episodes in Appendix Table C.3, with realized backward depth $d_{\text{bwd}} \le 4$ at batch size 32) and 54 / 98 / 27 / 77 calls at $B = 256$ (capping realized depths at $d_{\text{bwd}} \le 2$ and $d_{\text{fwd}} \le 4$, so joined length $L \le 6$). Every predictor call across all four phases counts strictly against the shared cap $B$.

\subsection{Compute and Idle-GPU Runtime Accounting}

At $B = 500$ on an idle NVIDIA A100-SXM4-80GB GPU (mean $\pm$ SD across 20 sequential PushT rounds per arm, including all prior evaluations), Moonwalk (1.25 $\pm$ 0.05 s/round; 1.27 $\pm$ 0.03 s/round with GC) runs slightly faster than Forward RRT (1.34--1.35 $\pm$ 0.06 s/round) at matched predictor calls (496.3 vs. 496.5--497.4 actual calls/round). A plausible explanation is that Moonwalk's 52 verification calls re-roll existing suffix actions through $f_\phi$ without extra flow-prior sampling (298 vs. 350 prior evaluations per round), though per-phase wall-clock profiling was not run separately. The trade-off is auxiliary training capacity: Moonwalk trains 26.52M offline auxiliary parameters per environment (20.12M for $g_\theta$ plus 3.20M each for $\pi_{\text{fwd}}, \pi_{\text{bwd}}$; 26.98M with $\pi_{\text{gc}}$) versus 3.20M--3.66M for Forward RRT and Forward RRT + GC. Because dense cross-tree descriptor distance scales quadratically with tree sizes before the $k_{\text{top}} = 64$ cutoff and we did not profile idle wall-clock latency or total FLOPs at $B \in \{750, 1250\}$, our cross-budget comparisons are strictly on equal predictor-call budgets rather than equal FLOPs or high-budget wall-clock time. Full resource and idle-GPU runtime accounting across all 9 evaluated planner families appears in Appendix Table B.3.

%% file: sections/protocol.tex
\section{Experimental Protocol and Statistical Inference}

Our experimental suite tests Moonwalk across complementary evaluation regimes: obstacle-separated navigation (Wall, PointMaze), contact-rich manipulation (PushT 200), an independently generated PushT evaluation cohort (Fresh120) from a neutral geometric controller, and task-horizon scaling ($H_{\text{goal}} \in \{5, 10, 15\}$).

\subsection{Frozen World Models and Offline Training Splits}

Across all three environments (PushT, PointMaze, and Wall), the publicly released DINO-WM visual encoder $E$ and forward predictor $f_\phi$ remain frozen with zero modified forward weights. All auxiliary networks---backward predictor $g_\theta$, state priors $\pi_{\text{fwd}}, \pi_{\text{bwd}}$, goal-conditioned prior $\pi_{\text{gc}}$ (trained 20,000 steps for the primary 4 $\times$ 2 suite), and the ablation controls in \S{}6.1---are trained strictly on the released offline trajectories for each environment. On PushT, we hold out the final 1,000 episodes of the released training split and train all auxiliary networks on the remaining 17,685 trajectories.

\subsection{Evaluation Cohorts and Goal Reachability}

\begin{enumerate}
\item \textbf{Wall (100 start--goal pairs $\times$ 3 seeds = 300 trials/arm; 3 MPC rounds; $B \in \{256, 500\}$):} Drawn with fixed seeds (1, 100, 199, \dots{}) placing start and goal on opposite sides of the central divider wall, requiring passage through the doorway. Success requires 2D position distance $\lVert s^{\text{goal}}_{:2} - s^{\text{cur}}_{:2}\rVert_2 < 4.5$.
\item \textbf{PointMaze (100 start--goal pairs $\times$ 3 seeds = 300 trials/arm; 4 MPC rounds; $B \in \{256, 500\}$):} Drawn uniformly from the open U-shaped corridor, with 15 pairs falling on opposite arms requiring a Cross-U detour around the divider. Success requires 2D position distance $\lVert s^{\text{goal}}_{:2} - s^{\text{cur}}_{:2}\rVert_2 < 0.5$. Across saved simulator rollouts, 100/100 pairs in Wall and 100/100 pairs in PointMaze were verified reachable within the allotted rounds.
\item \textbf{PushT 200 (hard manipulation development benchmark; 200 pairs $\times$ 3 seeds = 600 trials/arm, $G = 181$ independent source-trajectory clusters; goal horizon $H_{\text{goal}} = 10$ macro blocks, 4 rounds; $B \in \{256, 500, 750, 1250\}$, $\alpha = 0.1$):} \textit{Tests difficult contact-rich pushing including large rotations, used during planner development.} It combines 152 unfiltered rollouts (\textit{New Unfiltered}) and 24 large-rotation rollouts (75$^\circ$ to <90$^\circ$, \textit{New Hard}) from a fixed LeRobot keypoint diffusion policy, plus 24 large-rotation clips (\textit{Known Hard}) from five held-out archive trajectories. Every goal is verified reachable by replaying its 10 recorded ground-truth (\textit{witness}) action blocks (50 sub-steps); physical success requires joint 4-coordinate Euclidean error < 20 px and block angle error < 20$^\circ$ (Appendix Table B.1). Diagnostic ablations in \S{}6 use fixed leading slices of PushT 200: \textbf{PushT 100} (first 100 cases $\times$ 3 seeds, $n = 300, G = 94$) and \textbf{PushT 60} (first 60 cases, seed 0, $n = 60$).
\item \textbf{Fresh120 (independently generated PushT evaluation benchmark; 120 pairs $\times$ 3 seeds = 360 trials/arm, $G = 120$; $H_{\text{goal}} = 10$, 4 rounds; $B \in \{256, 500, 750, 1250\}$, $\alpha = 0.1$):} \textit{Tests generalization to 120 start--goal pairs generated independently of both the demonstration policy and all planners.} Each pair is rolled out for 10 macro blocks by a neutral geometric pushing controller (exact equations in Appendix Table B.1) and accepted only if it meets the cohort's \textit{acceptance bounds} (initial success is false, block translation $\ge$ 15 px or rotation $\ge$ 12$^\circ$, angular displacement < 90$^\circ$, and joint displacement < 250 px; 0/120 fallbacks, 0/120 initially solved). Compared with PushT 200 (median rotation 27.2$^\circ$, path straightness---defined as start-to-goal block displacement divided by cumulative block path length---0.430, 94/200 exceeding Fresh120's acceptance bounds), Fresh120 trajectories are straighter with smaller rotations (median 16.5$^\circ$, straightness 0.955, 0/120 exceeding bounds), so Fresh120 tests generalization to an independently generated, smoother pushing distribution. An earlier single-seed default-cost run (\S{}6.1--6.2, Figure 6C) used \textbf{Fresh112}, consisting of the first 112 starts generated before 8 additional starts from the same geometric controller were appended to reach 120.
\item \textbf{PushT Horizon Sweep (short-to-long goal horizons; $H_{\text{goal}} \in \{5, 10, 15\}$, 100 starts/horizon, 1 seed, $B = 500$, $\alpha = 0.1$):} \textit{Tests how each planner scales as task length and episode round budget grow together} (2, 4, and 6 rounds for $H_{\text{goal}} = 5, 10, 15$; note $\pi_{\text{gc}}$ is trained on offsets $\Delta \le 12$ and thus evaluated out-of-range at $H_{\text{goal}} = 15$). Because $H_{\text{goal}} = 10$ uses the same generator seed sequence as Fresh120, its 100 starts coincide with the first 100 starts of Fresh120 at seed 0 and $B = 500$; thus the 42,720 table entries across 15 settings and 8 arms represent 41,920 unique planner evaluations (5,240 matched 8-arm sets across \textasciitilde{}700 distinct start--goal pairs), and $H_{\text{goal}} = 10$ is not independent of Fresh120 (excluding $H_{\text{goal}} = 10$ leaves 77/84 higher observed success and 59/84 Holm-significant). An additional exploratory check on an external 50-task PushT suite from concurrent work (Preplay; Jin et al., 2026) appears in Appendix C.5.
\end{enumerate}

Across all cohorts and planners, an episode terminates early at the first round boundary $r \in \{1, \dots, R\}$ at which the simulator's physical success criterion holds (for example, 600 PushT 200 Moonwalk episodes execute 1,939 rounds rather than 2,400).

\subsection{\texorpdfstring{Primary 4 $\times$ 2 Design and Statistical Protocol}{Primary 4 × 2 Design and Statistical Protocol}}

Our primary evaluation (\S{}5) crosses four planners (Forward RRT, iCEM, KPIECE, and Moonwalk) with two action priors (State-Conditioned and Goal-Conditioned, GC), holding the call budget $B$, terminal cost, and upper horizon cap $H_{\text{eff}}(r)$ identical across all eight arms. Note that while all arms share the same upper horizon cap, their effective search depths differ by design: tree planners evaluate plans up to $H_{\text{eff}}(r) \le 10$ blocks, whereas iCEM always plans fixed 5-block trajectories matching the 5-block execution stride.

\vspace{\baselineskip}
\textbf{Baseline Configurations, Tuning, and Provenance.} Forward RRT and KPIECE are our reimplementations of Gao et al. (2026) under identical latent representations, descriptors, scoring operations, learned priors, and 70\% search / 30\% polish budget split. KPIECE projects descriptors $\Phi(z)$ onto the top two standardized principal components of the offline reference set $\mathcal{R}$, discretizes into grid cells of width 0.5, selects exterior (border) cells with probability inversely proportional to occupancy ($1/\text{count}$) to override parent selection on the 90\% reference-target slots, and retains the exact same 10\% goal-bias slots as Forward RRT (across all 600 PushT 200 trials at $B = 500$, KPIECE + GC consumes 496.8 actual calls/round, matching Forward RRT + GC at 496.6 and Moonwalk at 496.5; Appendix Table B.3 reports 497.0 and 496.3 from the separate 20-round timing sample). iCEM warm-starts iteration 1 by rolling out $N = \max(4, \lfloor B/25 \rfloor)$ 5-block sequences from the matched prior ($\pi_{\text{fwd}}$ or $\pi_{\text{gc}}$), then runs 4 colored-noise refinement iterations ($\beta = 1.5$, 5 iterations total, $H = 5$, consuming 250 / 500 / 750 / 1,250 calls across the four budgets), keeping top $K = \max(2, \lfloor B/125 \rfloor)$ elites per iteration ($\lfloor K/2 \rfloor$ elites plus elite mean carried forward within each round, with no cross-round elite reuse and std floors 0.05/0.02). Moonwalk's 30\%/15\%/55\% search split, depth caps ($D_{\text{fwd}} = D_{\text{bwd}} = 5$), and PushT cost weight ($\alpha = 0.1$) were developed on PushT 200 (where lowering $\alpha$ from 1.0 to 0.1 improves Forward RRT by +7.8 pp while leaving Moonwalk essentially unchanged, Table C.2) and frozen across subsequent PushT runs. Chronologically, Fresh112 ($\alpha = 1.0$) and Table C.1 ($\alpha = 0.1$) were evaluated on Fresh120 under the earlier Fixed-10 protocol before the $H_{\text{eff}}(r)$ boundary condition was added; all primary results in \S{}5 then re-ran Fresh120 from scratch under $H_{\text{eff}}(r)$ with those frozen hyperparameters. Additional non-backward learned controls (Direct Suffix, GC Finisher, Cost-to-Go, GC Policy) and Gaussian or default-cost baselines are evaluated separately in \S{}6.1 and Appendix C.

Trials are paired across arms by start state, goal observation, and planner seed. For every paired contrast, we compute 95\% confidence intervals with a paired cluster percentile bootstrap (40,000 resamples, seed 20261209) and two-sided $p$-values with a paired cluster sign-flip permutation test (40,000 flips, minimum $p = 1/40{,}001 \approx 0.000025$), clustering by source trajectory group ($G = 181$ on PushT 200, $G = 120$ on Fresh120, and $G = 100$ on Wall, PointMaze, and the horizon sweep). We apply Holm--Bonferroni correction across the 15 settings within each of the six matched-prior contrast families (Moonwalk vs. each forward planner under the state prior, and Moonwalk + GC vs. each under the GC prior; full tables in Appendix Tables A.1 and A.1b). Throughout \S{}5, we distinguish \textit{higher/lower observed success} (any directional difference) from \textit{Holm-significant} differences (within-family Holm-adjusted $p < 0.05$). All intervals and $p$-values condition on a single auxiliary training run per environment and therefore reflect variance over tasks and planner seeds rather than retraining variance (examined across three training bundles in \S{}6.2).

%% file: sections/results.tex
\section{Main Results: Does Backward Suffix Grafting Beat Forward Search? (Q1)}

We report the primary 4 $\times$ 2 evaluation (41,920 unique paired planner evaluations across 15 settings; see \S{}4.2 for the $H_{\text{goal}} = 10$ / Fresh120 overlap), comparing Moonwalk both against its matched forward-only counterpart (Forward RRT) and against KPIECE and iCEM. Each subsection pairs State-vs.-GC figures (Figures 2--5) with full 8-arm tables (Tables 1A--1C), where bold marks the highest observed rate in each prior group and \texttt{*} marks Holm-adjusted $p < 0.05$ vs. matched-prior Forward RRT. Complete paired contrasts, confidence intervals, and Holm $p$-values against all three baselines appear in Appendix Tables A.1 and A.1b.

\subsection{Navigation: Low-Budget Gains and Near-Ceiling Accuracy (Wall and PointMaze)}

\textbf{Takeaway:} Under the state prior, Moonwalk achieves higher observed success than every forward planner across all navigation settings (98.0\% on Wall and 99.7\% on PointMaze at 500 calls). Under GC, Moonwalk + GC achieves similar observed success at 256 calls to 500-call Forward RRT + GC on PointMaze, whereas adding GC degrades all tree planners on Wall at 500 calls (Figure 2, Table 1A).

\begin{itemize}
\item \textbf{PointMaze (2$\times$ observed budget reduction, with Cross-U qualification):} At 256 calls, Moonwalk (94.3\%) and Moonwalk + GC (97.7\%) achieve Holm-significant gains over all three forward families by +7.0 to +15.7 pp (all Holm $p \le 0.0245$). At 256 calls, Moonwalk + GC's observed solve rate (97.7\%) is comparable to Forward RRT + GC's 500-call rate (97.3\%). At 500 calls, Moonwalk reaches 99.7\% (299/300; Holm-significant over KPIECE and iCEM, non-significant +2.7 pp vs. Forward RRT, Holm $p = 0.3944$). Stratifying PointMaze at 256 calls under GC shows that the aggregate gain comes from the 85 non-Cross-U pairs (253/255 vs. 227/255), while the 15 Cross-U detour pairs are approximately tied (40/45 vs. 41/45); these trials therefore do not establish a specific Cross-U detour advantage.
\item \textbf{Wall (when GC helps vs. hurts):} Under the state prior, Moonwalk achieves the highest observed success at both 256 calls (90.7\%; Holm-significant over KPIECE and iCEM, non-significant +4.7 pp vs. Forward RRT, Holm $p = 0.1778$) and 500 calls (98.0\%; Holm-significant over iCEM, non-significant +1.3 pp vs. Forward RRT, Holm $p = 0.9727$). Under GC, Moonwalk + GC has higher observed success than KPIECE + GC and iCEM + GC and matches Forward RRT + GC at 500 calls (93.0\%), while showing lower observed success than Forward RRT + GC at 256 calls (-3.3 pp, raw $p = 0.1356$, Holm $p = 0.8136$). At 256 calls, adding GC raises Forward RRT (86.0\% to 92.3\%) and KPIECE (83.3\% to 86.7\%); by contrast, at 500 calls, adding GC degrades Moonwalk (98.0\% to 93.0\%, -5.0 pp, raw $p = 0.011$), Forward RRT (96.7\% to 93.0\%), and KPIECE (94.0\% to 91.0\%). One plausible---though untested---explanation is that direct goal conditioning steers proposals toward the central divider wall rather than encouraging exploration around the doorway.
\end{itemize}

\par\medskip\noindent\begin{minipage}{\linewidth}
\captionsetup{type=figure}
\centering
\includegraphics[width=0.90\textwidth]{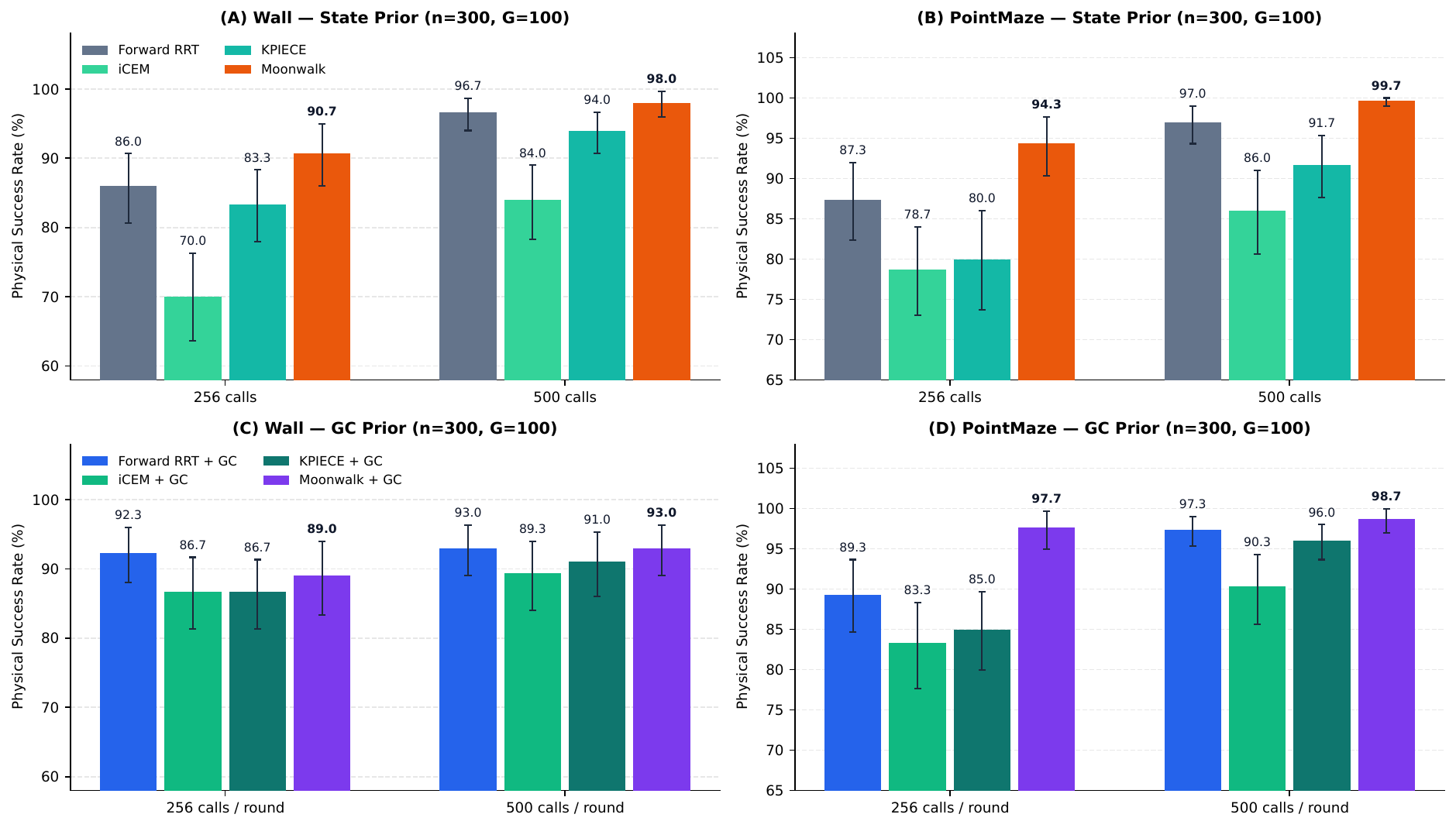}
\caption{Navigation success rates on Wall and PointMaze under the unified finite-horizon protocol (n = 300 trials/arm, G = 100 source groups). Top row (A--B): State-conditioned prior (Forward RRT, iCEM, KPIECE, Moonwalk). Bottom row (C--D): Goal-conditioned prior (+ GC). Error bars show 95\% source-cluster bootstrap intervals.}
\end{minipage}\par\medskip

\par\medskip\noindent\begin{minipage}{\linewidth}
\captionsetup{type=table}
\centering
\scriptsize\setlength{\tabcolsep}{3.5pt}
\renewcommand{\thetable}{1A}
\caption{Navigation (Wall and PointMaze; $H_{\text{eff}}(r) = \min(10, \text{rem})$ with remaining episode blocks $\text{rem} = 5(R - r + 1)$ applied identically to all 8 arms). Bold marks the highest observed solve rate within each prior group; \texttt{*} marks Holm-adjusted $p < 0.05$ vs. matched-prior Forward RRT across the $m = 15$ family (full paired deltas, CIs, and Holm $p$-values vs. all three forward baselines in Appendix Tables A.1 and A.1b).}
\begin{adjustbox}{max width=\textwidth}
\begin{tabular}{lccccccccc}
\toprule
Setting ($n = 300, G = 100$) & Calls & Fwd RRT & iCEM & KPIECE & Moonwalk & Fwd RRT + GC & iCEM + GC & KPIECE + GC & Moonwalk + GC \\
\midrule
\textbf{Wall} & 256 & 86.0\% & 70.0\% & 83.3\% & \textbf{90.7\%} & \textbf{92.3\%} & 86.7\% & 86.7\% & 89.0\% \\
\textbf{Wall} & 500 & 96.7\% & 84.0\% & 94.0\% & \textbf{98.0\%} & \textbf{93.0\%} & 89.3\% & 91.0\% & \textbf{93.0\%} \\
\textbf{PointMaze} & 256 & 87.3\% & 78.7\% & 80.0\% & \textbf{94.3\%*} & 89.3\% & 83.3\% & 85.0\% & \textbf{97.7\%*} \\
\textbf{PointMaze} & 500 & 97.0\% & 86.0\% & 91.7\% & \textbf{99.7\%} & 97.3\% & 90.3\% & 96.0\% & \textbf{98.7\%} \\
\bottomrule
\end{tabular}
\end{adjustbox}
\end{minipage}\par\medskip

\subsection{Contact-Rich Manipulation: Independently Generated Fresh120 vs. Development PushT 200}

\textbf{Takeaway:} On the independently generated Fresh120 cohort, Moonwalk achieves Holm-significant gains over every forward planner across all four budgets under both priors, reaching similar observed success at 256 calls to the strongest matched forward baselines at 1,250 calls. On PushT 200, KPIECE + GC leads at 256 calls before plateauing near 43.5\%, whereas Moonwalk + GC scales steadily to 57.0\% at 1,250 calls, with its largest GC-prior margins on $\ge$60$^\circ$ rotations (Figures 3--4, Table 1B).

\begin{enumerate}
\item \textbf{State-prior gains (Figure 3A--B):} Moonwalk achieves higher observed success than Forward RRT and iCEM in all 8/8 PushT cells and than KPIECE in 7/8 (lower observed success at PushT 200 @ 256: -0.8 pp, Holm $p = 0.755$). From 500 to 1,250 calls on PushT 200, Moonwalk (42.0\%--50.5\%) achieves Holm-significant gains over every state-prior baseline by +6.7 to +20.3 pp (all Holm $p \le 0.0272$), and on Fresh120 across all four budgets by +9.7 to +27.8 pp (all Holm $p \le 0.0030$).
\item \textbf{Compute crossover under GC on PushT 200 (Figure 3D):} At 256 calls, KPIECE + GC (34.5\%) significantly leads Moonwalk + GC (28.2\%, Holm $p = 0.033$). At this tightest budget, Moonwalk's fixed split (54 backward / 98 forward / 27 verification calls) expands at most two backward levels ($d_{\text{bwd}} \le 2$) and four forward levels ($d_{\text{fwd}} \le 4$; \S{}3.3), whereas KPIECE + GC devotes all 179 search calls to GC-guided forward exploration; the observed crossover is consistent with Moonwalk benefiting from additional search capacity, though this experiment does not isolate which component drives the improvement. Past 500 calls (where KPIECE + GC at 42.8\% and Moonwalk + GC at 42.7\% are nearly tied, with KPIECE + GC consuming 496.8 actual calls/round), KPIECE + GC plateaus at 43.3\%--43.5\% while Moonwalk + GC climbs to 57.0\% at 1,250 calls (+9.2 pp over Forward RRT + GC, +13.5 pp over KPIECE + GC, and +20.7 pp over iCEM + GC, all Holm $p \le 0.0016$, and +6.5 pp over state-only Moonwalk). In an exploratory scaling contrast from 256 to 1,250 calls, Moonwalk + GC's margin over Forward RRT + GC grows by +9.7 pp [+4.3, +15.1] on PushT 200 versus +1.9 pp [-5.0, +8.9] on Fresh120.
\item \textbf{Fresh120 efficiency (Figure 3C):} Under GC, Moonwalk + GC achieves Holm-significant gains over every forward baseline at all four budgets (12/12 Holm $p \le 0.0324$). At just 256 calls, Moonwalk (69.4\%) and Moonwalk + GC (70.3\%) already achieve similar observed success to the strongest corresponding forward baselines at 1,250 calls (69.2\% for state iCEM and 69.7\% for iCEM + GC; full range 54.7\%--69.7\% across all six forward arms) under a 4.88$\times$ smaller call cap.
\item \textbf{Hard-regime and large-rotation gains on PushT 200 (Figure 4):} High-budget gains are not confined to Fresh120's smoother trajectories. At 1,250 calls, Moonwalk + GC leads Forward RRT + GC both outside Fresh120's acceptance bounds (+10.3 pp [+4.2, +16.5], raw $p = 0.0028$, 94 cases) and inside (+8.2 pp [+1.7, +14.3], raw $p = 0.0215$, 106 cases; overlapping intervals do not establish a subgroup difference). Under the GC prior on $\ge$60$^\circ$ rotations (Figure 4B), Moonwalk + GC reaches 40.3\% vs. 17.2\%--25.3\% across GC forward baselines (11.3\%--25.3\% across both priors; illustrated qualitatively on an 86.0$^\circ$ rotation in Figure 8), whereas under the state prior (Figure 4A) Moonwalk's margin over Forward RRT is +4.9 / +9.9 / +5.9 pp across the three rotation strata.
\end{enumerate}

\par\medskip\noindent\begin{minipage}{\linewidth}
\captionsetup{type=figure}
\centering
\includegraphics[width=\textwidth]{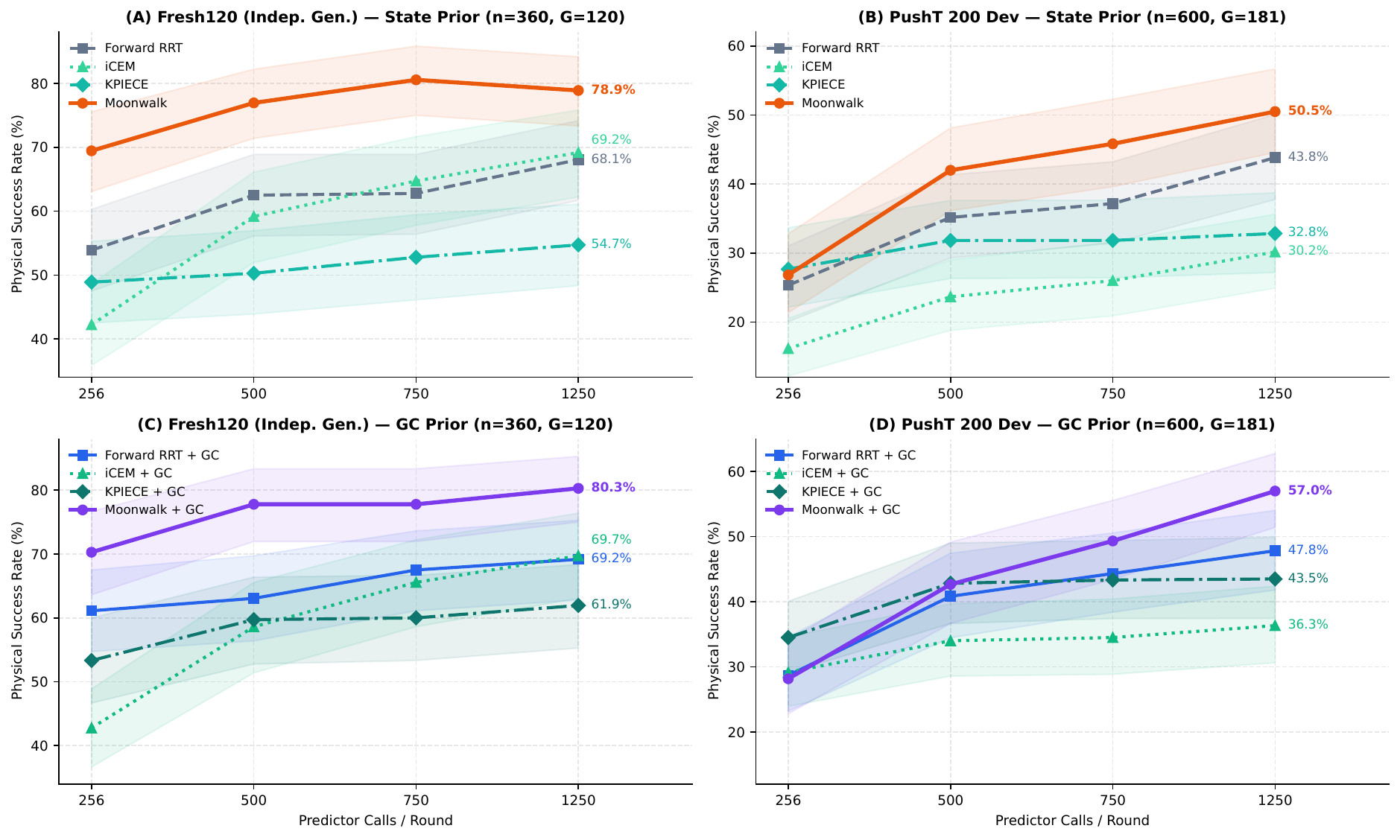}
\caption{Compute-budget scaling on PushT across four predictor-call budgets (256, 500, 750, and 1,250 calls/round; $\alpha$ = 0.1; categorical x-axis spacing). Left column (A, C): Independently generated Fresh120 starts (n = 360/arm, G = 120). Right column (B, D): Development PushT 200 cohort (n = 600/arm, G = 181). Top row: State prior; bottom row: GC prior. Shaded bands show 95\% source-cluster bootstrap intervals.}
\end{minipage}\par\medskip

\par\medskip\noindent\begin{minipage}{\linewidth}
\captionsetup{type=figure}
\centering
\includegraphics[width=\textwidth]{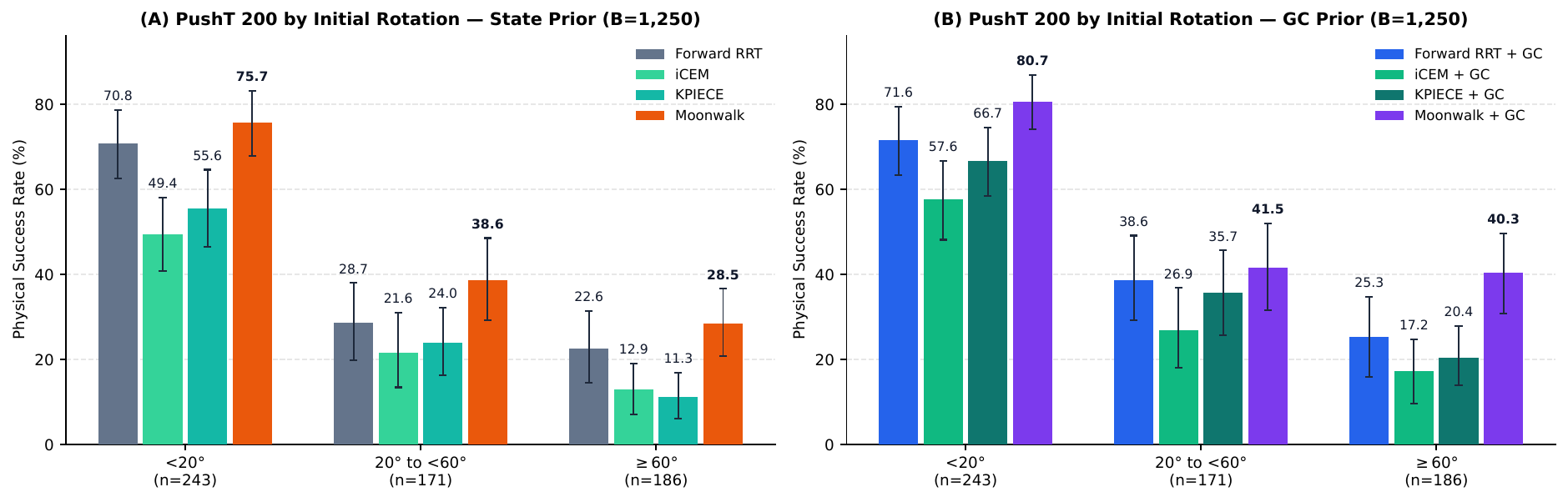}
\caption{PushT 200 solve rates at 1,250 calls/round (unified finite-horizon protocol, $\alpha$ = 0.1) stratified by initial block rotation (<20$^\circ$, 20$^\circ$ to <60$^\circ$, and $\ge$60$^\circ$). (A) State prior. (B) GC prior. Error bars show 95\% source-cluster bootstrap intervals.}
\end{minipage}\par\medskip

\par\medskip\noindent\begin{minipage}{\linewidth}
\captionsetup{type=table}
\centering
\scriptsize\setlength{\tabcolsep}{3.5pt}
\renewcommand{\thetable}{1B}
\caption{PushT compute-budget scaling across all 4 planner families and both priors on independently generated Fresh120 starts and development PushT 200 ($\alpha = 0.1$, $H_{\text{eff}}(r) = \min(10, \text{rem})$ with $\text{rem} = 5(R - r + 1)$). Bold marks the highest observed solve rate within each prior group; \texttt{*} marks Holm-adjusted $p < 0.05$ vs. matched-prior Forward RRT across the $m = 15$ family (full paired deltas, CIs, and Holm $p$-values vs. all three forward baselines in Appendix Tables A.1 and A.1b).}
\begin{adjustbox}{max width=\textwidth}
\begin{tabular}{lccccccccc}
\toprule
Cohort ($\alpha = 0.1$) & Calls & Fwd RRT & iCEM & KPIECE & Moonwalk & Fwd RRT + GC & iCEM + GC & KPIECE + GC & Moonwalk + GC \\
\midrule
\textbf{Fresh120} (360, 120) & 256 & 53.9\% & 42.2\% & 48.9\% & \textbf{69.4\%*} & 61.1\% & 42.8\% & 53.3\% & \textbf{70.3\%*} \\
\textbf{Fresh120} (360, 120) & 500 & 62.5\% & 59.2\% & 50.3\% & \textbf{76.9\%*} & 63.1\% & 58.6\% & 59.7\% & \textbf{77.8\%*} \\
\textbf{Fresh120} (360, 120) & 750 & 62.8\% & 64.7\% & 52.8\% & \textbf{80.6\%*} & 67.5\% & 65.6\% & 60.0\% & \textbf{77.8\%*} \\
\textbf{Fresh120} (360, 120) & 1,250 & 68.1\% & 69.2\% & 54.7\% & \textbf{78.9\%*} & 69.2\% & 69.7\% & 61.9\% & \textbf{80.3\%*} \\
\textbf{PushT 200} (600, 181) & 256 & 25.3\% & 16.2\% & \textbf{27.7\%} & 26.8\% & 28.7\% & 29.2\% & \textbf{34.5\%} & 28.2\% \\
\textbf{PushT 200} (600, 181) & 500 & 35.2\% & 23.7\% & 31.8\% & \textbf{42.0\%*} & 40.8\% & 34.0\% & \textbf{42.8\%} & 42.7\% \\
\textbf{PushT 200} (600, 181) & 750 & 37.2\% & 26.0\% & 31.8\% & \textbf{45.8\%*} & 44.3\% & 34.5\% & 43.3\% & \textbf{49.3\%} \\
\textbf{PushT 200} (600, 181) & 1,250 & 43.8\% & 30.2\% & 32.8\% & \textbf{50.5\%*} & 47.8\% & 36.3\% & 43.5\% & \textbf{57.0\%*} \\
\bottomrule
\end{tabular}
\end{adjustbox}
\end{minipage}\par\medskip

\subsection{\texorpdfstring{Task-Horizon Scaling (PushT $H_{\text{goal}} \in \{5, 10, 15\}$)}{Task-Horizon Scaling (PushT H{goal} in {5, 10, 15})}}

\textbf{Takeaway:} Moonwalk and Moonwalk + GC achieve higher observed success than all three forward families at every tested task horizon ($H_{\text{goal}} \in \{5, 10, 15\}$ at 500 calls/round, where goal horizon and episode round budget scale together), with 10/12 Holm-significant margins at $H_{\text{goal}} = 5$--10 and +6.0 to +17.0 pp observed leads at $H_{\text{goal}} = 15$ (Figure 5, Table 1C).

At $H_{\text{goal}} = 5$ (2 rounds), Moonwalk + GC reaches 88.0\%, beating all GC baselines by +16.0 to +21.0 pp (all Holm $p \le 0.0026$), while state-prior Moonwalk (82.0\%) is Holm-significant over KPIECE and iCEM and +8.0 pp (Holm $p = 0.4863$) over Forward RRT. At $H_{\text{goal}} = 10$ (4 rounds; overlapping the first 100 starts of Fresh120, \S{}4.2), Moonwalk reaches 85.0\% vs. 47.0\%--65.0\% for forward planners (all Holm $p \le 0.0022$), while Moonwalk + GC (79.0\%) is Holm-significant over KPIECE + GC and iCEM + GC and +15.0 pp (Holm $p = 0.1112$) over Forward RRT + GC. At the harder $H_{\text{goal}} = 15$ horizon (6 rounds), both Moonwalk variants reach 30.0\% vs. 13.0\%--24.0\% (Holm-significant over KPIECE, KPIECE + GC, and iCEM; +6.0 pp [-3.0, +15.0] vs. Forward RRT + GC, Holm $p = 1.000$ at $n = 100$).

\par\medskip\noindent\begin{minipage}{\linewidth}
\captionsetup{type=figure}
\centering
\includegraphics[width=\textwidth]{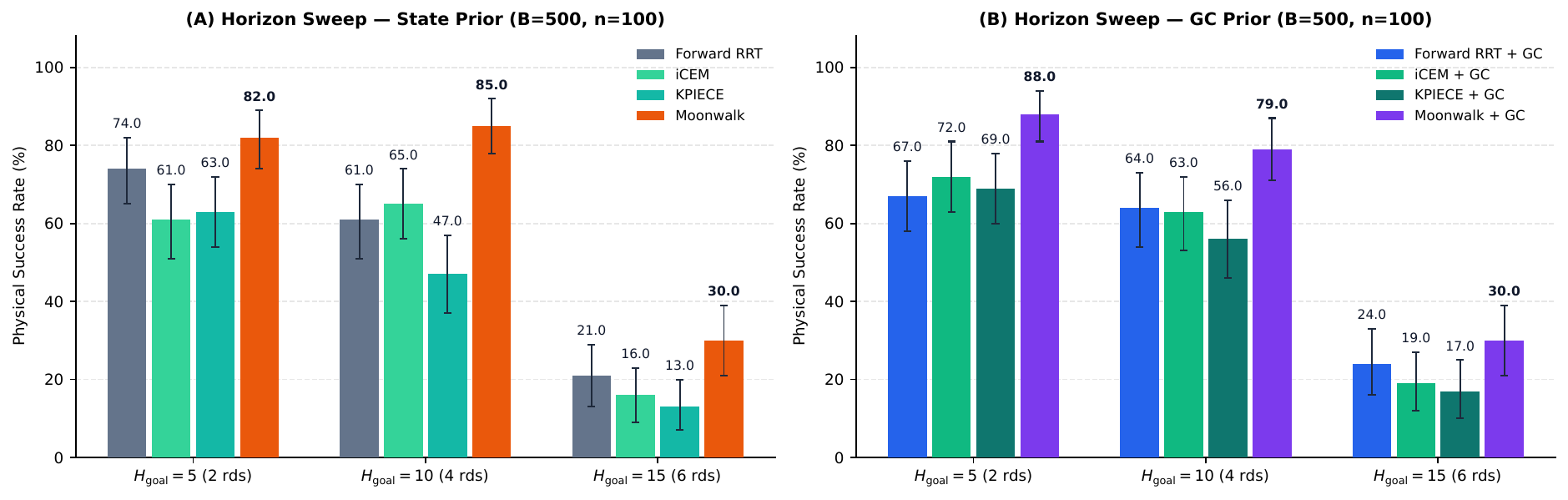}
\caption{PushT task-horizon scaling at 500 calls/round across proportional episode budgets ($H_{\text{goal}} \in \{5, 10, 15\}$; $n = 100$ starts/horizon). (A) State prior. (B) GC prior. Error bars show 95\% bootstrap intervals.}
\end{minipage}\par\medskip

\par\medskip\noindent\begin{minipage}{\linewidth}
\captionsetup{type=table}
\centering
\scriptsize\setlength{\tabcolsep}{3.5pt}
\renewcommand{\thetable}{1C}
\caption{PushT goal-horizon sweep at 500 calls/round across all 8 arms (100 fresh starts per horizon; goal horizon and round budget scale together). Bold marks the highest observed solve rate within each prior group; \texttt{*} marks Holm-adjusted $p < 0.05$ vs. matched-prior Forward RRT across the $m = 15$ family (full paired deltas, CIs, and Holm $p$-values vs. all three forward baselines in Appendix Tables A.1 and A.1b).}
\begin{adjustbox}{max width=\textwidth}
\begin{tabular}{lccccccccc}
\toprule
Horizon ($B = 500, n = 100$) & Rounds & Fwd RRT & iCEM & KPIECE & Moonwalk & Fwd RRT + GC & iCEM + GC & KPIECE + GC & Moonwalk + GC \\
\midrule
\textbf{PushT $H_{\text{goal}}=5$} & 2 & 74.0\% & 61.0\% & 63.0\% & \textbf{82.0\%} & 67.0\% & 72.0\% & 69.0\% & \textbf{88.0\%*} \\
\textbf{PushT $H_{\text{goal}}=10$} & 4 & 61.0\% & 65.0\% & 47.0\% & \textbf{85.0\%*} & 64.0\% & 63.0\% & 56.0\% & \textbf{79.0\%} \\
\textbf{PushT $H_{\text{goal}}=15$} & 6 & 21.0\% & 16.0\% & 13.0\% & \textbf{30.0\%} & 24.0\% & 19.0\% & 17.0\% & \textbf{30.0\%} \\
\bottomrule
\end{tabular}
\end{adjustbox}
\end{minipage}\par\medskip

%% file: sections/mechanism.tex
\section{Why Does Moonwalk Work? Controls, Mechanism, and Practical Limits (Q2--Q4)}

We next examine whether the simpler non-backward alternatives we implemented from the same offline data can replace Moonwalk (\S{}6.1, Q2), which internal components contribute to its gains (\S{}6.2, Q3), and which practical engineering choices matter most (\S{}6.3, Q4). While the primary 4 $\times$ 2 suite in \S{}5 and the \S{}6.2 host-selection controls enforce $H_{\text{eff}}(r)$, the other archived control and mechanistic studies in \S{}6.1--6.2 used a fixed 10-block horizon cap without final-round truncation (denoted Fixed-10 in Appendix Table A.3). On PushT 200 at $B = 500$ and $\alpha = 0.1$, enforcing $H_{\text{eff}}(r)$ shifts tree solve rates by less than 1 pp (41.2\% to 42.0\% for Moonwalk, 42.0\% to 42.7\% for Moonwalk + GC, and 40.7\% to 40.8\% for Forward RRT + GC; Table C.1 vs. Table 1B). For 5-block iCEM + GC, whose horizon rule $\min(5, \text{rem}) \equiv 5$ is invariant, the archived and primary runs match on 600/600 Round-1 outcomes and 590/600 4-round outcomes (33.7\% vs. 34.0\%, net +2 trials from 10 later-round divergences across separate CUDA runs).

\subsection{Can Simpler Non-Backward Alternatives Replace Backward Search? (Q2)}

\textbf{Takeaway:} At default cost ($\alpha = 1.0$), Direct Suffix (27.0\%) and GC Finisher (26.3\%) achieve similar observed success to state-prior Forward RRT (26.7\%), while the critic-equipped planner (15.7\%) and standalone GC policy (5.7\%) perform worse than their respective search-based references; all four small-MLP controls (3.5M--4.1M parameters) trail Moonwalk (41.0\%) by 14.0--35.3 pp (Table 2; evaluated at $\alpha = 1.0$ where forward trees are weakest). Against the goal-conditioned forward prior under the primary protocol ($\alpha = 0.1$, Table 1B), Moonwalk's advantage is robust on Fresh120 and budget-dependent on PushT 200.

To test whether simpler auxiliary networks built from the same offline data can replace the 20.1M-parameter backward predictor, Table 2 compares four non-backward planner arms built from three learned auxiliary network types ($\pi_{\text{dir}}$, $V_\psi$, and $\pi_{\text{gc}}$) alongside Forward RRT, Forward RRT + GC, and Moonwalk at DINO-WM's released default $\alpha = 1.0$ (in the matched $\alpha$ sweep of Table C.2, Moonwalk stays essentially unchanged at 40.5\%--41.0\% while Forward RRT drops from 34.2\% to 26.5\%; full specifications appear in Appendix Table B.2, and additional CEM/iCEM/KPIECE comparisons appear in Appendix Tables A.2 and C.1--C.4):
\begin{itemize}
\item \textbf{Direct Suffix + Forward RRT ($\pi_{\text{dir}}$, 4.14M params):} Predicts a 3-block action suffix directly from $(z_u, z_g)$ without recursive backward dynamics, grafted onto top forward nodes ranked by terminal cost and verified/polished within the same 500 calls.
\item \textbf{GC Finisher + Forward RRT:} Keeps Moonwalk's exact state-only forward tree and replaces the backward tree with a 2-block closed-loop rollout of $\pi_{\text{gc}}$.
\item \textbf{Cost-to-Go Critic ($V_\psi$, 3.55M params):} A learned latent temporal-distance critic (validation mean absolute error 0.1526, held-out Spearman $\rho = 0.845$) replacing terminal L2 MSE inside Forward RRT + GC (Table 2).
\item \textbf{GC Policy (Closed-Loop, $\pi_{\text{gc}}$, 3.66M params, 0 predictor calls):} Executes $\pi_{\text{gc}}$ directly in closed loop (re-encoding after every macro block) without tree search or world-model rollouts.
\end{itemize}

All four small-MLP controls trail Moonwalk by 14.0--35.3 pp at $\alpha = 1.0$ (all Holm $p \le 0.0005$; Forward RRT + GC trails by 8.0 pp, Holm $p = 0.0027$, Appendix Table A.2), reflecting the specific 3.5M--4.1M MLP implementations tested at default cost rather than ruling out higher-capacity alternatives. Under the primary $\alpha = 0.1$ / $H_{\text{eff}}(r)$ protocol (Table 1B), upgrading the forward prior is a particularly effective non-backward alternative on PushT 200 (Forward RRT + GC reaches 40.8\% / 44.3\% / 47.8\% vs. 42.0\% / 45.8\% / 50.5\% for state-prior Moonwalk at 500--1,250 calls, and KPIECE + GC leads at 500 calls at 42.8\%), whereas on Fresh120 state-prior Moonwalk leads Forward RRT + GC by +8.3 to +13.9 pp across all four budgets (Table 1B). Additional $\alpha = 0.1$ shooting comparisons (+8.3 to +18.9 pp over iCEM + GC / CEM + GC) and navigation CEM baselines (+16.3 to +23.0 pp) appear in Appendix Tables C.1 and C.4; on Fresh112 ($\alpha = 1.0$), Moonwalk reaches 82.1\% vs. 74.1\% for iCEM + GC (+8.0 pp [-1.8, +17.9], raw $p = 0.163$).

Two targeted diagnostics clarify how these specific direct-suffix and critic implementations behave:
\begin{itemize}
\item \textbf{Direct Suffix underperforms despite valid standalone chunks:} Replaying the first $d \in \{1, 2, 3\}$ blocks of $\pi_{\text{dir}}$'s predicted 3-block chunk open-loop in the simulator from ground-truth witness states $d$ blocks before the goal ($n = 100$ PushT 200 cases) solves 47.0\% at depth 1, 31.0\% at depth 2, and 22.0\% at depth 3, showing that $\pi_{\text{dir}}$ learns valid goal-directed contact actions. Unlike Moonwalk, which expands variable-length (1--5 block) backward trees and matches candidate hosts via backward-predicted descriptors, this Direct Suffix control generates fixed 3-block suffixes from a 4.14M MLP without recursive backward states and attaches them only to goal-closest forward nodes (which our Goal-Only Host ablation in \S{}6.2 independently shows degrades even Moonwalk's own suffixes), yielding 27.0\% (-14.0 pp vs. Moonwalk). This control does not separately isolate capacity, suffix length, attachment rule, and recursive latent generation.
\item \textbf{Offline cost-to-go critics underperform MSE on imagined leaves:} On held-out real encoded frames ($n$ validation pairs), $V_\psi$ achieves Spearman $\rho = 0.845$. On planner-visited imagined forward leaves (60 starts $\times$ 24 leaves spanning depths 1--5), its median within-start rank correlation against physical goal distance is 0.513 versus 0.964 for simple latent L2 MSE, worsening median top-1 selection error from 99.3 px to 115.2 px (oracle 88.9 px). Because the held-out real-frame evaluation and imagined-leaf ranking use different target definitions and aggregation, we report both correlations descriptively rather than as a direct measure of distribution shift. (Within shortlisted join candidates in \S{}6.2, latent L2 correlation with position error is 0.613, possibly reflecting differences in candidate distributions.)
\end{itemize}

\par\medskip\noindent\begin{minipage}{\linewidth}
\captionsetup{type=table}
\centering
\scriptsize\setlength{\tabcolsep}{2.5pt}\renewcommand{\arraystretch}{1.02}
\renewcommand{\thetable}{2}
\caption{Non-backward learned controls alongside their Forward RRT base arms and Moonwalk on PushT 200 at default cost $\alpha = 1.0$ (500 calls/round, $n = 600, G = 181$). \texttt{*} marks Holm-adjusted $p < 0.05$ across the archived 22-comparison core family (exact raw/Holm $p$-values and additional default-cost CEM/iCEM/KPIECE arms appear in Appendix Tables A.2 and C.1--C.4).}
\begin{tabularx}{\textwidth}{>{\raggedright\arraybackslash}X l l l l l}
\toprule
Planner Arm (PushT 200, $\alpha = 1.0, B = 500$, $n = 600, G = 181$) & All 200 ([95\% CI]) & Unfiltered (/456) & New Hard (/72) & Known Hard (/72) & $\Delta$ (Moonwalk - Comp) \\
\midrule
\textbf{Moonwalk} & \textbf{41.0\%} [35.0, 47.4] & \textbf{48.9\%} (223) & 15.3\% (11) & 16.7\% (12) & --- \\
Moonwalk + GC & \textbf{41.0\%} [35.3, 46.9] & 47.1\% (215) & \textbf{16.7\%} (12) & \textbf{26.4\%} (19) & 0.0 pp \\
Forward RRT & 26.7\% [21.3, 32.5] & 32.9\% (150) & 5.6\% (4) & 8.3\% (6) & \textbf{+14.3 [+10.2, +18.6]*} \\
Forward RRT + GC & 33.0\% [27.4, 39.0] & 39.5\% (180) & 13.9\% (10) & 11.1\% (8) & \textbf{+8.0 [+4.0, +12.0]*} \\
\textbf{Direct Suffix + Forward RRT} & 27.0\% [21.7, 32.8] & 33.1\% (151) & 5.6\% (4) & 9.7\% (7) & \textbf{+14.0 [+9.7, +18.4]*} \\
\textbf{GC Finisher + Forward RRT} & 26.3\% [21.2, 31.9] & 31.8\% (145) & 8.3\% (6) & 9.7\% (7) & \textbf{+14.7 [+10.5, +19.0]*} \\
\textbf{Cost-to-Go + Forward RRT GC} & 15.7\% [11.7, 20.0] & 18.2\% (83) & 8.3\% (6) & 6.9\% (5) & \textbf{+25.3 [+19.6, +31.3]*} \\
\textbf{GC Policy (Closed-Loop, 0 calls)} & 5.7\% [3.4, 8.2] & 6.1\% (28) & 4.2\% (3) & 4.2\% (3) & \textbf{+35.3 [+29.5, +41.5]*} \\
\bottomrule
\end{tabularx}
\end{minipage}\par\medskip

\subsection{What Inside Moonwalk Contributes to the Gains? (Q3)}

We examine six mechanistic questions about Moonwalk's design: backward depth and cost sensitivity (Figure 6), join verification (Figure 7A) and independent tree growth, backward-state host selection, CEM suffix refinement, model-error diagnostics (Figure 7B), and consistency across training bundles (Figure 7C).

\subsubsection*{How deep should the backward tree go, and how sensitive is it to terminal cost?}

\textbf{Takeaway:} At $B = 500$, performance peaks at a depth cap of $D_{\text{bwd}} = 3$, and Moonwalk stays stable across terminal-cost weights where Forward RRT degrades sharply (Figure 6, Appendix Table C.2).

\begin{itemize}
\item \textbf{Diminishing returns beyond $D_{\text{bwd}} = 3$ at $B = 500$ (Figure 6A):} On PushT 200 ($B = 500, n = 400$), success rises monotonically from 32.8\% ($D_{\text{bwd}} = 1$, isolating a one-step backward anchor) to 38.0\% ($D_{\text{bwd}} = 2$) and peaks at 41.5\% at $D_{\text{bwd}} = 3$ (+8.8 pp vs. $D_{\text{bwd}} = 1$, Holm $p = 0.0006$), with no further gain at $D_{\text{bwd}} = 5$ (41.0\%). Note that at $B = 500$ ($B_{\text{bwd}} = 105$, batch 32), realized backward depth is at most 4 (\S{}3.3), so the $D_{\text{bwd}} = 5$ arm effectively tests depth $\le 4$ and does not measure depth 5 at 750--1,250 calls; accumulated backward prediction error is one plausible explanation for the observed plateau past depth 3.
\item \textbf{Terminal-cost robustness (Figure 6B--C):} Holding $\alpha_{\text{descriptor}} = 1.0$ fixed and sweeping $\alpha_{\text{cost}} \in \{0.0, 0.1, 1.0\}$ leaves Moonwalk nearly invariant (40.0\%--41.0\%), whereas Forward RRT drops to 26.5\% at default $\alpha_{\text{cost}} = 1.0$ (+6.2 to +14.5 pp gains across all weights). On Fresh112 at $\alpha = 1.0$ (Figure 6C), Moonwalk solves 82.1\% vs. 74.1\% (iCEM + GC, raw $p = 0.163$), 67.0\% (Forward RRT, Holm $p = 0.035$), and 63.4\% (Forward RRT + GC).
\end{itemize}

\par\medskip\noindent\begin{minipage}{\linewidth}
\captionsetup{type=figure}
\centering
\includegraphics[width=\textwidth]{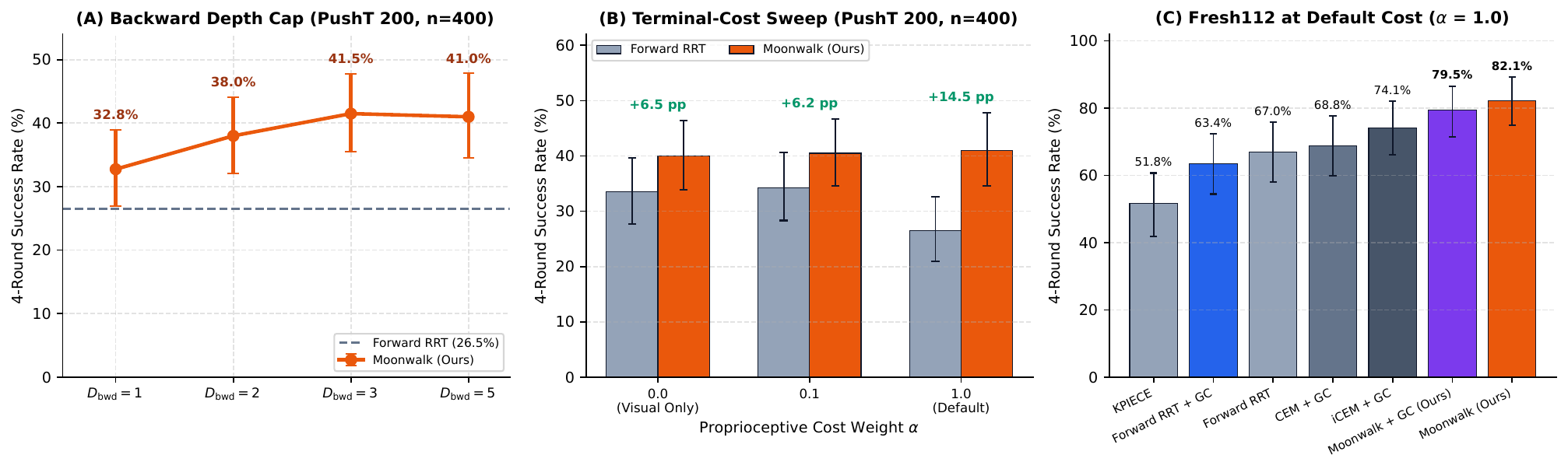}
\caption{Sensitivity ablations and default-cost generalization. (A) Moonwalk solve rate across backward depth caps $D_{\text{bwd}} \in \{1, 2, 3, 5\}$ on PushT 200 ($B = 500$, $n = 400, G = 181$). (B) Sensitivity of Forward RRT and Moonwalk to proprioceptive cost weight $\alpha_{\text{cost}} \in \{0.0, 0.1, 1.0\}$ with descriptor weight $\alpha_{\text{descriptor}} = 1.0$ held fixed ($n = 400, G = 181$). (C) Single-seed solve rates across Moonwalk and six archived comparators (seven arms total) on Fresh112 at default $\alpha = 1.0$. Error bars show 95\% source-cluster bootstrap intervals.}
\end{minipage}\par\medskip

\subsubsection*{Does frozen-forward verification (and independent tree growth) actually matter?}

\textbf{Takeaway:} In archived default-cost ablations ($\alpha = 1.0$), frozen-forward verification with fallback adds +7.3 pp over nearest-descriptor selection (Figure 7A), and growing the two trees independently beats 50\% one-way attraction by +4.5 pp.

\begin{itemize}
\item \textbf{Forward verification + fallback (Figure 7A, PushT 100, $n = 300, G = 94, \alpha = 1.0$):} Starting from identical RNG keys gives all three arms the exact same Round-1 trees and candidate shortlist; in 278/300 trials (92.7\%), the three arms select a different Round-1 action sequence and diverge thereafter. Relative to Nearest Join (34.7\%), frozen-forward verification with fallback (Moonwalk, 42.0\%) adds +7.3 pp ([+2.3, +12.7], 36/14 discordant paired trials, raw $p = 0.0083$). The individual increments (Verified Join at 39.7\%, +5.0 pp, raw $p = 0.071$; adding fallback +2.3 pp, raw $p = 0.064$) are directional rather than individually significant.
\item \textbf{Independent trees show higher observed success than one-way attraction (not plotted in Figure 7A):} Independent growth ($p_{\text{back}} = 0$) achieves higher observed success than 50\% one-way attraction with suffix grafting ($p_{\text{back}} = 0.5$) on PushT 200 (41.0\% vs. 36.5\%, +4.5 pp [+1.0, +8.0], raw $p = 0.0140$, Holm $p = 0.0799$) and PushT 100 (42.0\% vs. 35.7\%), and outperforms attraction-only \textit{without} suffix grafting (25.3\%, raw $p = 0.000025$, Holm $p = 0.0005$, which changes two design components simultaneously).
\end{itemize}

\par\medskip\noindent\begin{minipage}{\linewidth}
\captionsetup{type=figure}
\centering
\includegraphics[width=\textwidth]{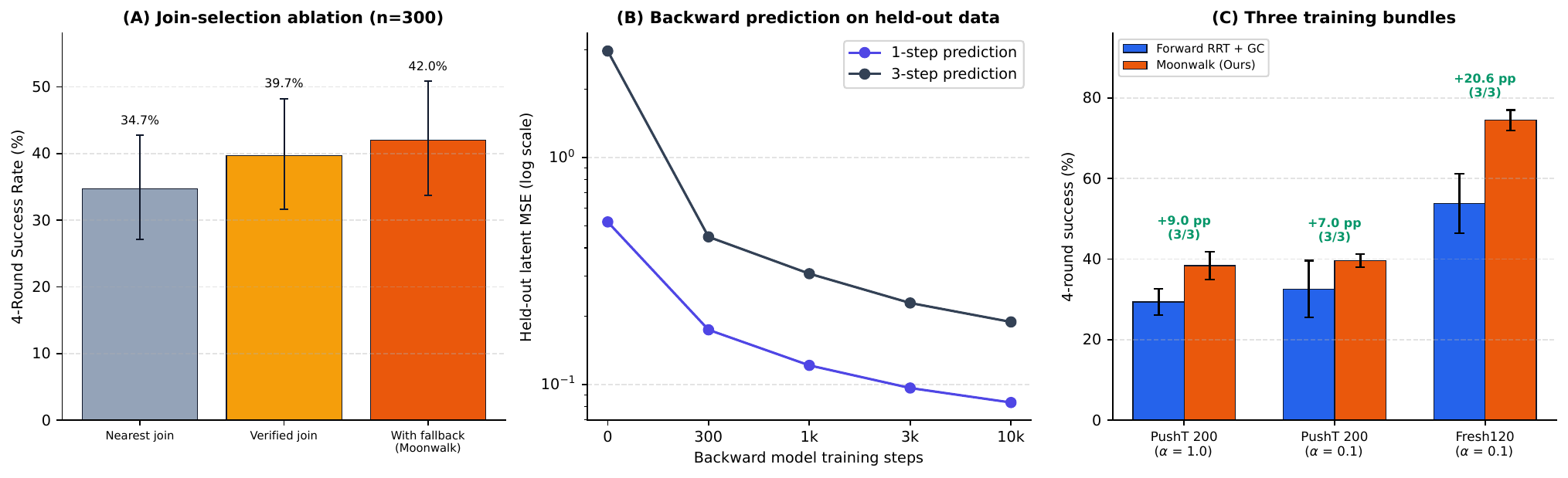}
\caption{Mechanism, backward-model learning curve, and training-bundle check. (A) Isolated join-selection ablation on PushT 100 ($n = 300, G = 94$, exact 105/193/52/150 budget; identical Round-1 trees and candidates; error bars = 95\% cluster bootstrap CIs). (B) Held-out 1-step and 3-step backward latent MSE during a standalone backward-only training run. (C) Mean $\pm$ SD solve rates across three training bundles on PushT 200 and Fresh120 comparing state-prior Moonwalk vs. Forward RRT + GC (noting shorter 3k/10k backward-only training on Bundles 1--2).}
\end{minipage}\par\medskip

\subsubsection*{Do backward-predicted states matter for choosing where to attach suffixes?}

\textbf{Takeaway:} Conditional on Moonwalk's shortlisted backward suffixes, backward-guided host selection substantially improves success relative to two alternative attachment rules (-6.7 pp under random same-depth hosts and -13.7 pp under goal-only host ranking). Permuting hosts within the filtered shortlist produces a smaller observed change (-0.8 pp), suggesting that identifying promising attachment regions is an important function of backward prediction.

A backward tree produces both \textit{action suffixes} and \textit{predicted latent states} $z_v$. To test how much $z_v$ contributes to choosing \textit{where} in $T_{\text{fwd}}$ to attach shortlisted suffixes, we compare Moonwalk against three attachment controls on full PushT 200 ($n = 600, G = 181, B = 500, \alpha = 0.1, H_{\text{eff}}(r)$). All three controls preserve Moonwalk's exact compute split, identical Round-1 forward/backward trees (before the intervention causes closed-loop execution to diverge), and budget-fitting backward suffixes (which were themselves shortlisted using $z_v$); these controls therefore isolate \textit{host selection conditional on Moonwalk's shortlist}, without independently swapping suffix action content:

\begin{itemize}
\item \textbf{Random Same-Depth} \textit{(replace each shortlisted forward host $u$ with a random same-depth node from $T_{\text{fwd}}$)}: drops solve rate from 42.0\% to 35.3\% (-6.7 pp [-10.2, -3.1], raw $p = 0.00090$), reverting to Forward RRT (35.2\%) and cutting join acceptance from 71.7\% to 45.7\%. The observed gap over random attachment grows across rounds (+0.5 pp after Round 1 to +6.7 pp after Round 4; exploratory difference +6.2 pp [+1.9, +10.3]).
\item \textbf{Goal-Only Host} \textit{(keep Moonwalk's exact budget-fitting shortlist of backward suffixes, but replace their forward attachment hosts with feasible nodes in $T_{\text{fwd}}$ ranked solely by $\Phi$-distance to $z_g$)}: falls further to \textbf{28.3\%} (170/600; \textbf{-13.7 pp [-17.7, -9.8]}, 105/23 disc, raw $p = 0.000025$ vs. Moonwalk; -6.8 pp [-10.5, -3.3], raw $p = 0.00043$ vs. Forward RRT; 36.8\% join acceptance), consistent with multi-step backward suffixes needing to attach to predecessor states several steps \textit{before} the goal rather than states already near $z_g$.
\item \textbf{Shortlist Permutation} \textit{(keep the verified shortlist of forward hosts filtered by $z_v$, but permute hosts within that shortlist by depth)}: yields 41.2\% (-0.8 pp [-3.3, +1.6], raw $p = 0.598$ vs. Moonwalk; +5.8 pp [+2.1, +9.5], raw $p = 0.00375$ vs. Random Same-Depth). Within-depth permutation leaves singleton depth groups and repeated hosts unchanged (per-pair swap counts were not logged separately). The permutation result is consistent with shortlist membership being important; because the realized fraction of changed assignments was not recorded, the experiment cannot precisely separate the contributions of shortlist membership and exact host--suffix pairing.
\end{itemize}

\par\medskip\noindent\begin{minipage}{\linewidth}
\captionsetup{type=figure}
\centering
\includegraphics[width=0.84\textwidth]{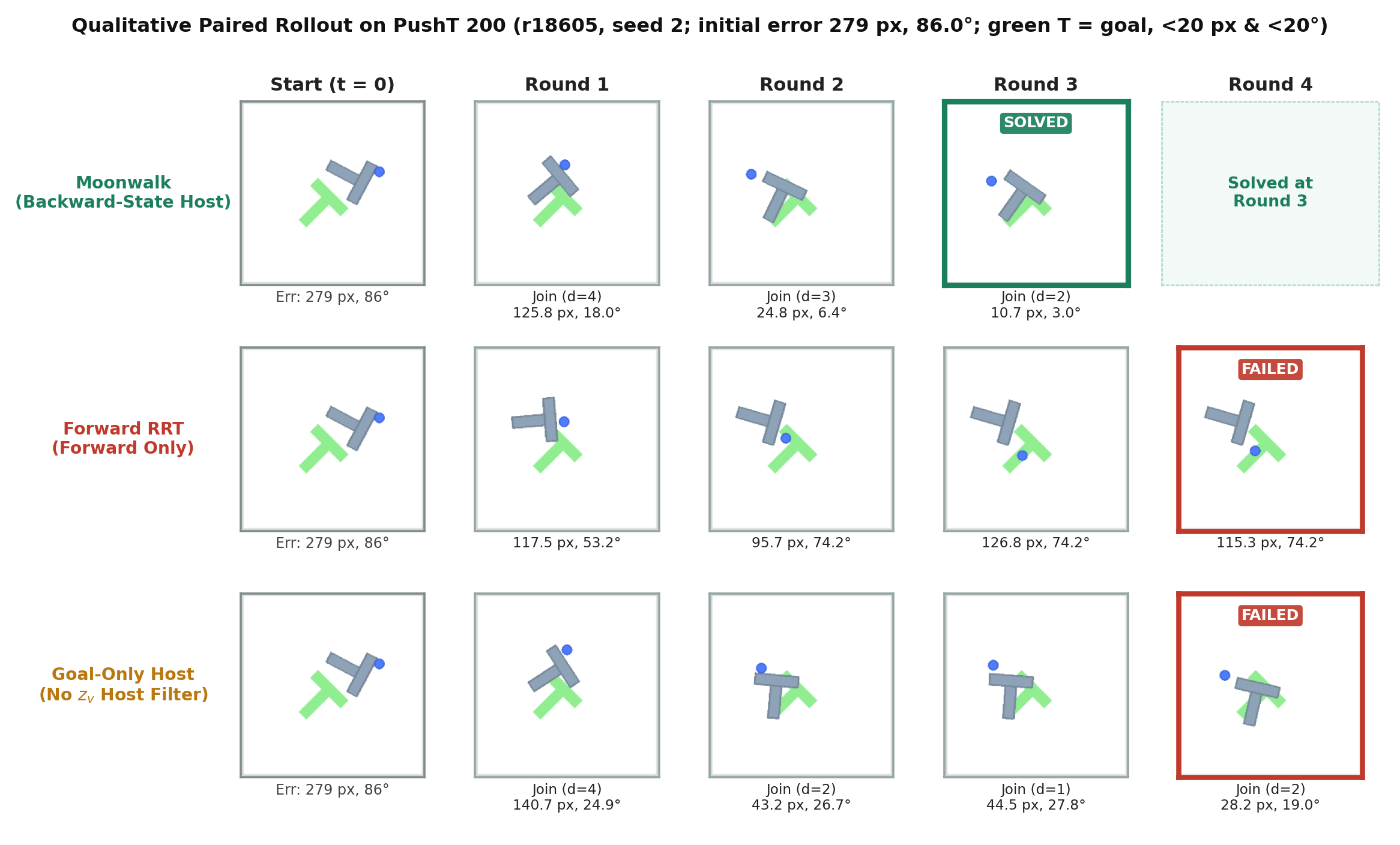}
\caption{Illustrative paired rollout on a hard 86.0$^\circ$ rotation in PushT 200 (case r18605, seed 2; initial error 279 px, 86.0$^\circ$ rotation; green T = goal; $B = 500, \alpha = 0.1$). Moonwalk (top) uses verified backward joins on all three rounds ($d = 4, 3, 2$) to rotate the T-block into alignment and reposition the pusher for the final push (10.7 px, 3.0$^\circ$ at Round 3). On the exact same start, goal, and seed, Forward RRT (middle) traps the pusher on the wrong side (74.2$^\circ$ error), and Goal-Only Host (bottom)---using the same shortlisted backward suffixes without $z_v$ host filtering---misaligns and misses the 20 px position threshold (28.2 px, 19.0$^\circ$).}
\end{minipage}\par\medskip
\FloatBarrier

\subsubsection*{Are backward actions executed verbatim, or refined by CEM?}

\textbf{Takeaway:} Phase 4 CEM substantially refines backward-origin action blocks rather than executing them verbatim, so backward suffixes act both as lookahead value guidance and as structured CEM initializations.

Across all 1,939 pooled PushT 200 Moonwalk rounds ($n = 600, B = 500, \alpha = 0.1$), a join is selected on 67.9\% of rounds (71.7\% episode-averaged), and backward blocks enter the 5-block executed prefix on 52.8\% of rounds (0.857 blocks/round; 56.4\% / 0.90 episode-averaged). Across the 539/600 episodes in which at least one backward block entered the executed 5-block prefix, Phase 4 CEM shifts those backward blocks by a mean normalized L2 displacement ($\lVert a^{\text{post}} - a^{\text{pre}} \rVert_2 / \sqrt{d_{\text{blk}}}$, where $d_{\text{blk}} = d_a \cdot \text{fs} = 10$ is the macro-block action dimension) of 0.750 (median 0.748, IQR 0.559--0.932; only 7.2\% < 0.25), closely matching the full-prefix mean (0.767). Backward suffixes thus serve as lookahead value guidance when the forward prefix fills all 5 executed blocks and as structured initializations for CEM when it has fewer than 5.

\subsubsection*{Why does an imperfect backward predictor still help (and where does forward drift limit it)?}

\textbf{Takeaway:} Probe-based open-loop backward validity decays steeply with depth (82.6\% to 30.6\%) and frozen-forward drift grows with horizon (0.047 to 0.305 MSE), yet across the 13 solvable Round-1 candidate sets, frozen-forward replay selects a physically successful join in 11/13 cases (84.6\% vs. 59.2\% mean random chance, exact Poisson-binomial $p = 0.0117$).

\begin{enumerate}
\item \textbf{Backward training curve (Figure 7B) and probe-based open-loop validity decay:} On a standalone backward-only training run (not a deployed planner checkpoint), 1-step held-out MSE falls from 0.521 to 0.096 (3k steps) and 0.083 (10k steps), while 3-step MSE falls from 2.956 to 0.229 and 0.189. On the deployed PushT backward checkpoint, probe-based open-loop physical validity (840 chains/depth via a ridge pose probe with zeroed velocities; no random-action null baseline computed) decays from 82.6\% (depth 1) to 53.2\% (depth 3) and 30.6\% (depth 5), consistent with the diminishing returns observed beyond $D_{\text{bwd}} = 3$ at $B = 500$.
\item \textbf{Measured forward-model drift:} In the archived 60-start PushT reliability audit (PushT 60, $\alpha = 1.0$), median latent MSE between frozen $f_\phi$'s open-loop predictions and true simulator frames rises from 0.047 (Block 1) to 0.144 (Block 5) and 0.305 (Block 10, higher at Block 10 than Block 1 in 58/60 witness trajectories). Across the 51 starts whose planner-selected Round-1 plan had length $\ge 5$ blocks, median drift rises similarly from 0.043 (Block 1) to 0.144 (Block 5, higher at Block 5 than Block 1 in 49/51 starts); drift over 6--10 blocks on joined plans and any optimizer's-curse gap remain unmeasured.
\item \textbf{Pre-polish open-loop candidate replay (1,507 Round-1 joins, PushT 60):} Predicted cost correlates moderately with physical position error (median within-start Spearman 0.613, IQR 0.317--0.848) but weakly with orientation error (0.148), yielding median top-1 regret of 3.0 px and 1.5$^\circ$ (P90: 22.3 px, 16.8$^\circ$). Across the 13/60 candidate sets containing at least one physically successful join (mean random success probability 59.2\%; the 13 per-start candidate fractions appear in Appendix Table A.3), frozen-forward ranking picks a winning join in 11/13 cases (84.6\%; exact upper-tail Poisson-binomial $p = 0.0117$ under independent uniform random selection within each candidate set; 6 succeeded where the forward fallback failed, 5 succeeded alongside a winning fallback, and 1 succeeded only on the fallback). Although pooled replay success falls sharply with suffix depth (28.5\%, 15.0\%, 7.0\%, 0.8\% across depths 1--4; +7.5 px [+2.1, +14.2] position error at depths 3--4 within matched start-and-length groups, binary difference inconclusive), 2/13 solvable sets succeeded exclusively at depths 3--4.
\end{enumerate}

\subsubsection*{How consistent are results across training bundles?}

\textbf{Takeaway:} State-prior Moonwalk achieves higher observed success than Forward RRT + GC in all three training bundles (Figure 7C), though Bundle 0 used a longer-trained 20k-step GC prior than Bundles 1--2 (10k steps), preventing formal variance claims.

Across three auxiliary training bundles, per-bundle solve rates (state-prior Moonwalk vs. Forward RRT + GC, $B = 500$, Fixed-10) are:
\begin{itemize}
\item \textbf{PushT 200 ($\alpha = 1.0$):} Bundle 0: 41.0\% vs. 33.0\% (+8.0 pp); Bundle 1: 34.5\% vs. 28.5\% (+6.0 pp); Bundle 2: 39.5\% vs. 26.5\% (+13.0 pp); mean $\pm$ SD: 38.3 $\pm$ 3.4\% vs. 29.3 $\pm$ 3.3\%.
\item \textbf{PushT 200 ($\alpha = 0.1$):} Bundle 0: 41.2\% vs. 40.7\% (+0.5 pp); Bundle 1: 39.5\% vs. 28.0\% (+11.5 pp); Bundle 2: 38.0\% vs. 29.0\% (+9.0 pp); mean $\pm$ SD: 39.6 $\pm$ 1.6\% vs. 32.6 $\pm$ 7.0\%.
\item \textbf{Fresh120 ($\alpha = 0.1$):} Bundle 0: 76.7\% vs. 62.2\% (+14.4 pp, 52/360); Bundle 1: 71.7\% vs. 50.8\% (+20.8 pp); Bundle 2: 75.0\% vs. 48.3\% (+26.7 pp); mean $\pm$ SD: 74.4 $\pm$ 2.5\% vs. 53.8 $\pm$ 7.4\%.
\end{itemize}

Note that Figure 7C compares state-prior Moonwalk against a GC baseline (cross-prior), and Bundle 0 uses the primary checkpoints (5k balanced $g_\theta$, 20k $\pi_{\text{gc}}$ with val loss 0.5056, 3 planner seeds) whereas Bundles 1--2 used shorter backward-only training (3k $\mathcal{L}_{\text{bwd}}$, 10k $\pi_{\text{gc}}$ with val loss 0.5308, 1 seed), confounding objective, training duration, and seed count; given these confounds, the gap between 20k-step and 10k-step GC priors is one possible explanation for the wider Forward RRT + GC spread.

\subsection{Practical Engineering Takeaways: Horizon Caps and Budget Splitting (Q4)}

\textbf{Takeaway:} Enforcing the remaining-horizon cap $H_{\text{eff}}(r)$ is particularly important for Moonwalk on Wall (lifting 500-call success from 88.0\% to 98.0\%), while performance is relatively insensitive to the exact verification split within the tested range.

\begin{itemize}
\item \textbf{Finite-horizon cap:} Without $H_{\text{eff}}(r) = \min(10, 5(R - r + 1))$, planners score 6--10-block trajectories even on the final round when only 5 blocks remain. Because grafted bidirectional plans are longer on average (5.57 vs. 5.07 blocks on uncapped Fixed-10 Wall at 500 calls), omitting this cap penalizes Moonwalk disproportionately, producing a Holm-significant deficit (88.0\% vs. 95.7\% for Forward RRT, -7.7 pp [-12.3, -3.0], Holm $p = 0.0245$ in Table A.2 row 14; failed Moonwalk trials averaged 7.35 planned blocks vs. 5.32 on solved trials). Enforcing $H_{\text{eff}}(r)$ across all arms removes this deficit (98.0\% vs. 96.7\%, Table 1A).
\item \textbf{Budget-split sensitivity:} On PushT 200 ($B = 500, n = 600, \alpha = 1.0$, run on Apple MPS where the reference arm scores 39.3\% vs. 41.0\% on CUDA in Table 2; Appendix Table C.3), varying the verification cap from 26 to 78 calls yields similar solve rates (40.0\% vs. 38.7\%). Halving backward expansion (105 to 50 calls) causes the largest observed drop (39.3\% to 35.2\%, -4.2 pp, Holm $p = 0.142$), leaving the exact optimum unresolved in this interior region.
\end{itemize}

%% file: sections/limitations.tex
\section{Limitations and Future Work}

\begin{enumerate}
\item \textbf{Single world-model family, deterministic 2D benchmarks, and budget range.} All experiments evaluate publicly released DINO-WM checkpoints in three deterministic 2D continuous-control simulators (PushT, PointMaze, and Wall) over call budgets $B \in \{256, 500, 750, 1250\}$, so our results do not yet establish transfer across other frozen visual world-model families or higher call budgets (where shooting methods such as iCEM narrow the gap on Fresh120). Generalization to stochastic dynamics, 3D contact-rich manipulation, physical robots, other latent world-model backbones, and stochastic or generative backward predictors for multimodal pre-images requires dedicated study. We will release all evaluation start--goal pairs and code upon publication.
\item \textbf{Auxiliary parameter and offline-data overhead.} Although the released encoder and forward predictor remain frozen, Moonwalk requires offline trajectories to train 26.52M auxiliary parameters per environment (20.12M for $g_\theta$ plus 3.20M each for $\pi_{\text{fwd}}$ and $\pi_{\text{bwd}}$) and to supply the reference descriptor set $\mathcal{R}$ at test time, compared with 3.20M--3.66M for Forward RRT and Forward RRT + GC. Idle-GPU runtime parity is measured only at 500 calls; high-budget latency and FLOPs scaling were not profiled.
\item \textbf{Protocol scope of secondary ablations, attachment-control boundaries, and training convergence.} While the primary 4 $\times$ 2 suite (\S{}5) and host-selection controls (\S{}6.2) use the unified $H_{\text{eff}}(r)$ protocol ($\alpha = 0.1$ on PushT, $\alpha = 1.0$ in navigation), the non-backward controls (Table 2) were trained as 3.5M--4.1M MLPs and evaluated at $\alpha = 1.0$, and Bundles 1--2 in Figure 7C used shorter backward-only training (3k/10k) than Bundle 0 (5k/20k). In addition, while continuing $\pi_{\text{gc}}$ from 20k to 40k steps with a cosine restart confirms that its validation loss already plateaus at 20k (\texttt{0.50634} at 40k vs. \texttt{0.50556} at 20k, Appendix Table B.1), planner re-evaluation on PushT 200 using the 40k checkpoint was not run. Our attachment controls show that, conditional on Moonwalk's shortlisted suffixes, backward-guided host selection substantially outperforms both random same-depth hosts (+6.7 pp) and goal-only host ranking (+13.7 pp), while independently swapping suffix action content (keeping hosts fixed), depth-5 sweeps at 1,250 calls, forward-model drift over 6--10 blocks on selected joined plans, and potential optimizer's-curse bias between accepted joins and fallbacks remain unmeasured.
\item \textbf{Regime boundaries against KPIECE + GC, GC priors, and untested planner families.} On PushT 200 at $B = 256$ (where realized backward depth is $\le$ 2), KPIECE + GC (34.5\%) significantly outperforms both Moonwalk + GC (28.2\%, raw $p = 0.005$, Holm $p = 0.033$) and Forward RRT + GC (28.7\%, raw $p = 0.007$), and matches Moonwalk + GC at 500 calls (42.8\% vs. 42.7\%) before plateauing past 500 calls (43.3\%--43.5\%). On Wall at 500 calls, adding GC degrades Moonwalk (-5.0 pp, raw $p = 0.011$) and lowers Forward RRT (-3.7 pp, raw $p = 0.101$). Gradient-based latent optimization, MCTS, MPPI, start-conditioned backward priors $\pi_{\text{bwd}}(a_t \mid z_{t+1}, z_0)$, and cross-round backward-tree reuse remain promising directions for future work.
\end{enumerate}

%% file: sections/conclusion.tex
\newpage\section{Conclusion}

In the tested frozen DINO-WM planners, an imperfect backward predictor can improve success under a fixed call budget by proposing action suffixes and narrowing down where to try them. On PushT, conditional on Moonwalk's shortlisted suffixes, replacing backward-guided attachment with random same-depth (-6.7 pp, raw $p = 0.00090$) or goal-only attachment (-13.7 pp, raw $p = 0.000025$) reduced success, while shuffling pairings within the shortlist had a smaller observed effect (-0.8 pp). In an archived $\alpha = 1.0$ ablation, replaying suffixes forward and retaining a forward-only fallback improved success by +7.3 pp (raw $p = 0.0083$) over choosing the closest latent pair.

Across 15 environment--budget--horizon settings under the state-conditioned prior, Moonwalk achieves higher observed success in 44/45 matched-prior comparisons (37/45 surviving within-family Holm--Bonferroni correction, zero significant losses), solving 98.0\% on Wall and 99.7\% on PointMaze at 500 calls. Paired with a goal-conditioned forward prior, Moonwalk + GC achieves higher observed success in 39/45 comparisons (27/45 Holm-significant). On PushT 200, it trails KPIECE + GC at 256 calls (28.2\% vs. 34.5\%), matches it at 500 calls, and pulls ahead as budget grows, reaching 57.0\% at 1,250 calls (+9.2 pp over Forward RRT + GC, +13.5 pp over KPIECE + GC, and +20.7 pp over iCEM + GC; exploratory +9.7 pp [+4.3, +15.1] scaling jump over Forward RRT + GC from 256 calls vs. +1.9 pp [-5.0, +8.9] on Fresh120). On the independently generated Fresh120 cohort, Moonwalk achieves 69.4\% and 70.3\% success at 256 calls under the state and GC priors, respectively---using approximately one-fifth (1/4.88) of the 1,250-call budget at which the strongest corresponding forward baselines reach 69.2\% and 69.7\%.

%% file: sections/appendix.tex
\newpage
\appendix
\counterwithin{table}{section}
\FloatBarrier\par\filbreak
\section{Complete Statistical Audit and Experiment Provenance}

\FloatBarrier\par\filbreak
\subsection{\texorpdfstring{Primary 4 $\times$ 2 Finite-Horizon Holm--Bonferroni Families ($m = 15$ each)}{Primary 4 × 2 Finite-Horizon Holm–Bonferroni Families (m = 15 each)}}

All intervals use 40,000 paired cluster bootstrap resamples (seed 20261209); all raw $p$-values are Monte Carlo estimates from 40,000 paired cluster sign-flip permutations (minimum $p = 1/40{,}001 \approx 0.000025$); Holm $p$ adjusts across all 15 settings within each contrast family.

\par\vspace{6pt}\noindent\begin{minipage}{\textwidth}
\centering
\scriptsize\setlength{\tabcolsep}{3.5pt}
\renewcommand{\thetable}{A.1}
\captionof{table}{Complete $m = 15$ Holm--Bonferroni audit for Moonwalk vs. Forward RRT under both priors. In an additional exploratory cross-prior family (\texttt{MW - RRT+GC}, $m = 15$), Holm-adjusted significance ($p < 0.05$) is achieved on PushT $H=10$ (0.0039), Fresh120@500 (0.0004), Fresh120@750 (0.0004), and Fresh120@1250 (0.0123), with zero Holm-significant losses in that cross-prior family (Table A.1b reports the single Holm-significant loss across the six primary matched-prior families, against KPIECE + GC at PushT200@256).}
\begin{adjustbox}{max width=\textwidth}
\begin{tabular}{lccccccc}
\toprule
Setting & $n, G$ & \texttt{MW - RRT} (\texttt{[95\% CI]}) & Disc (\texttt{A/\hspace{0pt}B}) & Raw / Holm $p$ & \texttt{MW+GC - RRT+GC} (\texttt{[95\% CI]}) & Disc (\texttt{A/\hspace{0pt}B}) & Raw / Holm $p$ \\
\midrule
Wall@256 & 300, 100 & \texttt{+4.7 [+0.7, +8.3]} & 26/12 & 0.0296 / 0.1778 & \texttt{-3.3 [-7.3, +0.3]} & 8/18 & 0.1356 / 0.8136 \\
Wall@500 & 300, 100 & \texttt{+1.3 [-1.3, +4.0]} & 9/5 & 0.4864 / 0.9727 & \texttt{0.0 [-3.0, +3.0]} & 13/13 & 1.0000 / 1.0000 \\
PointMaze@256 & 300, 100 & \textbf{\texttt{+7.0 [+2.7, +11.3]}} & 30/9 & 0.0027 / \textbf{0.0245} & \textbf{\texttt{+8.3 [+4.3, +13.0]}} & 28/3 & 0.00022 / \textbf{0.0025} \\
PointMaze@500 & 300, 100 & \texttt{+2.7 [+0.3, +5.3]} & 9/1 & 0.0789 / 0.3944 & \texttt{+1.3 [-0.3, +3.3]} & 7/3 & 0.2894 / 1.0000 \\
PushT $H=5$ & 100, 100 & \texttt{+8.0 [-1.0, +17.0]} & 15/7 & 0.1323 / 0.4863 & \textbf{\texttt{+21.0 [+12.0, +30.0]}} & 24/3 & 0.00007 / \textbf{0.0011} \\
PushT $H=10$ & 100, 100 & \textbf{\texttt{+24.0 [+14.0, +34.0]}} & 29/5 & 0.00012 / \textbf{0.0014} & \texttt{+15.0 [+4.0, +26.0]} & 24/9 & 0.0139 / 0.1112 \\
PushT $H=15$ & 100, 100 & \texttt{+9.0 [-1.0, +19.0]} & 18/9 & 0.1216 / 0.4863 & \texttt{+6.0 [-3.0, +15.0]} & 13/7 & 0.2616 / 1.0000 \\
Fresh120@256 & 360, 120 & \textbf{\texttt{+15.6 [+9.4, +21.7]}} & 90/34 & 0.000025 / \textbf{0.0004} & \textbf{\texttt{+9.2 [+3.3, +15.0]}} & 73/40 & 0.0036 / \textbf{0.0324} \\
Fresh120@500 & 360, 120 & \textbf{\texttt{+14.4 [+8.6, +20.3]}} & 85/33 & 0.000025 / \textbf{0.0004} & \textbf{\texttt{+14.7 [+8.9, +20.8]}} & 83/30 & 0.000025 / \textbf{0.0004} \\
Fresh120@750 & 360, 120 & \textbf{\texttt{+17.8 [+11.9, +23.6]}} & 90/26 & 0.000025 / \textbf{0.0004} & \textbf{\texttt{+10.3 [+5.0, +15.8]}} & 67/30 & 0.00070 / \textbf{0.0070} \\
Fresh120@1250 & 360, 120 & \textbf{\texttt{+10.8 [+6.1, +15.6]}} & 65/26 & 0.00005 / \textbf{0.0006} & \textbf{\texttt{+11.1 [+5.6, +16.7]}} & 71/31 & 0.00017 / \textbf{0.0021} \\
PushT200@256 & 600, 181 & \texttt{+1.5 [-2.3, +5.4]} & 60/51 & 0.4925 / 0.9727 & \texttt{-0.5 [-3.9, +2.8]} & 55/58 & 0.8443 / 1.0000 \\
PushT200@500 & 600, 181 & \textbf{\texttt{+6.8 [+2.4, +11.2]}} & 95/54 & 0.0036 / \textbf{0.0272} & \texttt{+1.8 [-2.4, +6.0]} & 79/68 & 0.4433 / 1.0000 \\
PushT200@750 & 600, 181 & \textbf{\texttt{+8.7 [+4.2, +13.3]}} & 106/54 & 0.00040 / \textbf{0.0040} & \texttt{+5.0 [+0.8, +9.3]} & 90/60 & 0.0269 / 0.1881 \\
PushT200@1250 & 600, 181 & \textbf{\texttt{+6.7 [+2.4, +11.0]}} & 101/61 & 0.0034 / \textbf{0.0272} & \textbf{\texttt{+9.2 [+4.7, +13.5]}} & 107/52 & 0.00012 / \textbf{0.0016} \\
\bottomrule
\end{tabular}
\end{adjustbox}
\end{minipage}\par\vspace{6pt}

\par\vspace{6pt}\noindent\begin{minipage}{\textwidth}
\centering
\footnotesize\setlength{\tabcolsep}{5pt}
\renewcommand{\thetable}{A.1b}
\captionof{table}{Complete $m = 15$ Holm--Bonferroni audit for Moonwalk vs. KPIECE and iCEM under both priors (complete paired cohorts across all 15 settings). \texttt{*} marks Holm $p < 0.05$.}
\begin{adjustbox}{max width=\textwidth}
\begin{tabular}{lcccc}
\toprule
Setting & \texttt{MW - KPIECE} (\texttt{[95\% CI]}, Holm $p$) & \texttt{MW - iCEM} (\texttt{[95\% CI]}, Holm $p$) & \texttt{MW+GC - KPIECE+GC} (\texttt{[95\% CI]}, Holm $p$) & \texttt{MW+GC - iCEM+GC} (\texttt{[95\% CI]}, Holm $p$) \\
\midrule
Wall@256 & \textbf{\texttt{+7.3 [+2.7, +12.0]}} (0.019*) & \textbf{\texttt{+20.7 [+15.0, +26.3]}} (0.0004*) & \texttt{+2.3 [-2.3, +7.0]} (1.000) & \texttt{+2.3 [-2.0, +6.3]} (0.703) \\
Wall@500 & \texttt{+4.0 [+1.0, +7.3]} (0.056) & \textbf{\texttt{+14.0 [+9.0, +19.3]}} (0.0004*) & \texttt{+2.0 [-1.0, +5.3]} (1.000) & \texttt{+3.7 [+0.0, +7.7]} (0.299) \\
PointMaze@256 & \textbf{\texttt{+14.3 [+8.0, +20.7]}} (0.0005*) & \textbf{\texttt{+15.7 [+10.0, +21.7]}} (0.0004*) & \textbf{\texttt{+12.7 [+8.0, +17.7]}} (0.0004*) & \textbf{\texttt{+14.3 [+9.3, +19.7]}} (0.0004*) \\
PointMaze@500 & \textbf{\texttt{+8.0 [+4.3, +12.3]}} (0.0004*) & \textbf{\texttt{+13.7 [+9.0, +18.7]}} (0.0004*) & \texttt{+2.7 [+0.0, +5.3]} (0.383) & \textbf{\texttt{+8.3 [+4.7, +12.7]}} (0.0004*) \\
PushT $H=5$ & \textbf{\texttt{+19.0 [+10.0, +28.0]}} (0.0019*) & \textbf{\texttt{+21.0 [+11.0, +31.0]}} (0.0015*) & \textbf{\texttt{+19.0 [+10.0, +29.0]}} (0.0026*) & \textbf{\texttt{+16.0 [+9.0, +24.0]}} (0.0006*) \\
PushT $H=10$ & \textbf{\texttt{+38.0 [+27.0, +49.0]}} (0.0004*) & \textbf{\texttt{+20.0 [+9.0, +31.0]}} (0.0022*) & \textbf{\texttt{+23.0 [+12.0, +34.0]}} (0.0022*) & \textbf{\texttt{+16.0 [+6.0, +26.0]}} (0.018*) \\
PushT $H=15$ & \textbf{\texttt{+17.0 [+8.0, +26.0]}} (0.0019*) & \textbf{\texttt{+14.0 [+5.0, +23.0]}} (0.0069*) & \textbf{\texttt{+13.0 [+5.0, +21.0]}} (0.033*) & \texttt{+11.0 [+2.0, +20.0]} (0.110) \\
Fresh120@256 & \textbf{\texttt{+20.6 [+13.9, +26.9]}} (0.0004*) & \textbf{\texttt{+27.2 [+20.8, +33.6]}} (0.0004*) & \textbf{\texttt{+16.9 [+11.4, +22.5]}} (0.0004*) & \textbf{\texttt{+27.5 [+21.1, +33.9]}} (0.0004*) \\
Fresh120@500 & \textbf{\texttt{+26.7 [+20.8, +32.8]}} (0.0004*) & \textbf{\texttt{+17.8 [+11.9, +23.9]}} (0.0004*) & \textbf{\texttt{+18.1 [+12.2, +24.2]}} (0.0004*) & \textbf{\texttt{+19.2 [+13.6, +25.0]}} (0.0004*) \\
Fresh120@750 & \textbf{\texttt{+27.8 [+21.7, +33.9]}} (0.0004*) & \textbf{\texttt{+15.8 [+10.0, +21.9]}} (0.0004*) & \textbf{\texttt{+17.8 [+12.5, +23.1]}} (0.0004*) & \textbf{\texttt{+12.2 [+6.9, +17.8]}} (0.0004*) \\
Fresh120@1250 & \textbf{\texttt{+24.2 [+18.1, +30.3]}} (0.0004*) & \textbf{\texttt{+9.7 [+4.4, +15.0]}} (0.0030*) & \textbf{\texttt{+18.3 [+13.1, +23.9]}} (0.0004*) & \textbf{\texttt{+10.6 [+5.3, +15.6]}} (0.0016*) \\
PushT200@256 & \texttt{-0.8 [-5.0, +3.4]} (0.755) & \textbf{\texttt{+10.7 [+6.9, +14.7]}} (0.0004*) & \textbf{\texttt{-6.3 [-10.5, -2.2]}} (0.033*) & \texttt{-1.0 [-5.1, +3.3]} (0.703) \\
PushT200@500 & \textbf{\texttt{+10.2 [+5.5, +14.9]}} (0.0004*) & \textbf{\texttt{+18.3 [+13.9, +22.9]}} (0.0004*) & \texttt{-0.2 [-5.2, +4.8]} (1.000) & \textbf{\texttt{+8.7 [+4.2, +13.4]}} (0.0016*) \\
PushT200@750 & \textbf{\texttt{+14.0 [+9.1, +19.0]}} (0.0004*) & \textbf{\texttt{+19.8 [+15.1, +24.7]}} (0.0004*) & \texttt{+6.0 [+0.9, +11.1]} (0.136) & \textbf{\texttt{+14.8 [+9.9, +20.1]}} (0.0004*) \\
PushT200@1250 & \textbf{\texttt{+17.7 [+12.8, +22.6]}} (0.0004*) & \textbf{\texttt{+20.3 [+15.2, +25.5]}} (0.0004*) & \textbf{\texttt{+13.5 [+8.6, +18.3]}} (0.0004*) & \textbf{\texttt{+20.7 [+15.8, +25.5]}} (0.0004*) \\
\bottomrule
\end{tabular}
\end{adjustbox}
\end{minipage}\par\vspace{6pt}

\FloatBarrier\par\filbreak
\subsection{Archived 22-Comparison Default-Cost Competitor Family}

\par\vspace{6pt}\noindent\begin{minipage}{\textwidth}
\centering
\scriptsize\setlength{\tabcolsep}{3.5pt}
\renewcommand{\thetable}{A.2}
\captionof{table}{Complete 22-comparison archived default-cost competitor audit.}
\begin{adjustbox}{max width=\textwidth}
\begin{tabular}{lcccccc}
\toprule
\# & Contrast (\texttt{A - B}, $\alpha = 1.0$ unless noted) & Cohort ($n, G$) & $\Delta$ \texttt{[95\% CI]} & Disc (\texttt{A/\hspace{0pt}B}) & Raw $p$ & Holm $p$ \\
\midrule
1 & PushT 200: Moonwalk vs. Forward RRT & 600, 181 & \texttt{+14.3 [+10.2, +18.6]} & 120 / 34 & 0.000025 & \textbf{0.0005} \\
2 & PushT 200: Moonwalk vs. Direct Suffix + RRT & 600, 181 & \texttt{+14.0 [+9.7, +18.4]} & 113 / 29 & 0.000025 & \textbf{0.0005} \\
3 & PushT 200: Moonwalk vs. GC Finisher + RRT & 600, 181 & \texttt{+14.7 [+10.5, +19.0]} & 114 / 26 & 0.000025 & \textbf{0.0005} \\
4 & PushT 200: Moonwalk vs. Cost-to-Go + Fwd RRT GC & 600, 181 & \texttt{+25.3 [+19.6, +31.3]} & 180 / 28 & 0.000025 & \textbf{0.0005} \\
5 & PushT 200: Moonwalk vs. CEM + GC & 600, 181 & \texttt{+13.2 [+8.3, +18.1]} & 118 / 39 & 0.000025 & \textbf{0.0005} \\
6 & PushT 200: Moonwalk vs. iCEM + GC & 600, 181 & \texttt{+13.7 [+8.8, +18.7]} & 116 / 34 & 0.000025 & \textbf{0.0005} \\
7 & PushT 200: Moonwalk vs. KPIECE & 600, 181 & \texttt{+14.3 [+9.6, +19.2]} & 124 / 38 & 0.000025 & \textbf{0.0005} \\
8 & PushT 200: Moonwalk vs. GC Policy (Closed-Loop) & 600, 181 & \texttt{+35.3 [+29.5, +41.5]} & 223 / 11 & 0.000025 & \textbf{0.0005} \\
9 & PushT 100: Moonwalk vs. 1-Way Attraction Only & 300, 94 & \texttt{+16.7 [+10.1, +23.4]} & 64 / 14 & 0.000025 & \textbf{0.0005} \\
10 & Wall@500 (Fixed-10): Two-Way Full-State vs. Fwd RRT & 300, 100 & \texttt{-12.7 [-18.0, -7.7]} & 9 / 47 & 0.000025 & \textbf{0.0005} \\
11 & PushT 200 Depth: Moonwalk $d=3$ vs. $d=1$ & 400, 181 & \texttt{+8.8 [+5.0, +12.6]} & 53 / 18 & 0.00005 & \textbf{0.0006} \\
12 & PushT 200: Moonwalk vs. Forward RRT + GC & 600, 181 & \texttt{+8.0 [+4.0, +12.0]} & 93 / 45 & 0.00025 & \textbf{0.0027} \\
13 & PointMaze@256 (Fixed-10): Moonwalk vs. Fwd RRT & 300, 100 & \texttt{+9.3 [+4.7, +14.3]} & 35 / 7 & 0.00037 & \textbf{0.0037} \\
14 & Wall@500 (Fixed-10): Moonwalk vs. Fwd RRT & 300, 100 & \texttt{-7.7 [-12.3, -3.0]} & 8 / 31 & 0.00272 & \textbf{0.0245} \\
15 & Wall@256 (Fixed-10): Moonwalk vs. Fwd RRT & 300, 100 & \texttt{+6.3 [+2.3, +10.3]} & 31 / 12 & 0.00402 & \textbf{0.0322} \\
16 & Fresh112 ($\alpha=1.0$): Moonwalk vs. Forward RRT & 112, 112 & \texttt{+15.2 [+5.4, +25.0]} & 25 / 8 & 0.00500 & \textbf{0.0350} \\
17 & PushT 200 ($\alpha=0.0$): Moonwalk vs. Fwd RRT & 400, 181 & \texttt{+6.5 [+1.6, +11.4]} & 70 / 44 & 0.01332 & 0.0799 \\
18 & PushT 200: Moonwalk vs. 1-Way Attraction + Graft & 600, 181 & \texttt{+4.5 [+1.0, +8.0]} & 74 / 47 & 0.01405 & 0.0799 \\
19 & PushT 200 ($\alpha=0.1$): Moonwalk vs. Fwd RRT & 400, 181 & \texttt{+6.2 [+1.3, +11.1]} & 64 / 39 & 0.01975 & 0.0799 \\
20 & PushT 100 (v4 same-cand verify): Verified vs. Unverified & 300, 94 & \texttt{+4.0 [+1.0, +7.2]} & 20 / 8 & 0.02050 & 0.0799 \\
21 & Fresh112 ($\alpha=1.0$): Moonwalk vs. iCEM + GC & 112, 112 & \texttt{+8.0 [-1.8, +17.9]} & 21 / 12 & 0.16350 & 0.3270 \\
22 & PointMaze@500 (Fixed-10): Moonwalk vs. Fwd RRT & 300, 100 & \texttt{+1.3 [-1.7, +4.0]} & 8 / 4 & 0.53121 & 0.5312 \\
\bottomrule
\end{tabular}
\end{adjustbox}
\end{minipage}\par\vspace{6pt}

Note on Table A.2 rows and seed pairing: Row 10 ("Two-Way Full-State") is an earlier variant that spliced backward-predicted latent states directly without forward re-roll; Row 14 is the uncapped Fixed-10 Wall@500 deficit resolved by $H_{\text{eff}}(r)$ in Table 1A; Row 20 is the earlier v4 verification-only run (24.3\% vs. 20.3\%, without fallback), distinct from the v5 clean 105/193/52/150 ablation in Figure 7A (39.7\% vs. 34.7\%, +5.0 pp, raw $p = 0.071$, and +7.3 pp with fallback, raw $p = 0.0083$). Cross-runner default-cost contrasts are not seed-paired on seed 0 (the earlier runner appended \texttt{0} to the RNG key whereas later runners omitted it on seed 0) while matching byte-identically on seeds 1--2; restricting cross-runner contrasts to seeds 1--2 ($n = 400$) leaves conclusions unchanged (e.g., Moonwalk vs. Direct Suffix: \texttt{+12.5} pp \texttt{[+7.9, +17.3]}).

\FloatBarrier\par\filbreak
\subsection{Experiment Provenance Matrix}

\par\vspace{6pt}\noindent\begin{minipage}{\textwidth}
\centering
\scriptsize\setlength{\tabcolsep}{2.5pt}\renewcommand{\arraystretch}{1.02}
\renewcommand{\thetable}{A.3}
\captionof{table}{Experiment provenance matrix across all primary, ablation, and diagnostic runs.}
\begin{tabularx}{\textwidth}{>{\raggedright\arraybackslash}p{0.10\textwidth} >{\raggedright\arraybackslash}p{0.16\textwidth} >{\raggedright\arraybackslash}p{0.12\textwidth} >{\raggedright\arraybackslash}X >{\raggedright\arraybackslash}p{0.07\textwidth} >{\raggedright\arraybackslash}p{0.12\textwidth} >{\raggedright\arraybackslash}p{0.07\textwidth} >{\raggedright\arraybackslash}p{0.10\textwidth}}
\toprule
Table / Figure & Experiment & Forward Checkpoint ($f_\phi$) & Backward Checkpoint ($g_\theta$) & Training Seeds & Cohort ($n$/arm, $G$) & Cost $\alpha$ & Horizon Protocol \\
\midrule
Tables 1A--1C / Figs. 2--5 & Primary 4 $\times$ 2 suite (Wall, PointMaze, Fresh120, PushT 200 + rotation, $H_{\text{goal}}$; all 8 arms) & Released DINO-WM (frozen) & Wall / PointMaze bwd-only (3k); PushT balanced (5k) & 1 (seed 0) & 300 / 300 / 360 / 600 / 100 & 1.0 (nav) / 0.1 (PushT) & $H_{\text{eff}} = \min(10, \text{rem})$ \\
\S{}6.2 (Grafting Controls) & Randomized \& goal-only host controls + CEM displacement & Released DINO-WM (frozen) & PushT balanced (5k) & 1 (seed 0) & PushT 200 (600, 181) & 0.1 & $H_{\text{eff}} = \min(10, \text{rem})$ \\
\S{}6.3 (Uncapped Wall) & Paired Fixed-10 Wall ablation (Moonwalk 88.0\% vs. Fwd RRT 95.7\%, -7.7 pp; vs. 98.0\% / 96.7\% under $H_{\text{eff}}$) & Released DINO-WM (frozen) & Wall bwd-only (3k) & 1 (seed 0) & Wall (300, 100) & 1.0 & Fixed 10 vs. $H_{\text{eff}}$ \\
Table 2 & PushT 200 non-backward learned controls (8 rows) & Released DINO-WM (frozen) & PushT balanced (5k) & 1 (seed 0) & PushT 200 (600, 181) & 1.0 & Fixed 10 \\
Table C.1 & Tuned-$\alpha$ multi-planner comparison (KPIECE/\allowbreak iCEM/\allowbreak CEM) & Released DINO-WM (frozen) & PushT balanced (5k) & 1 (seed 0) & PushT 200 / Fresh120 & 0.1 & Fixed 10 \\
Table C.2 / Fig. 6 & Depth \& $\alpha$ sweeps; Fresh112 & Released DINO-WM (frozen) & PushT balanced (5k) & 1 (seed 0) & 400, 181 / 112, 112 & \{0.0, 0.1, 1.0\} & Fixed 10 \\
Fig. 7A & Isolated join-selection verification (105/193/52/150) & Released DINO-WM (frozen) & PushT balanced (5k) & 1 (seed 0) & PushT 100 (300, 94) & 1.0 & Fixed 10 \\
Fig. 7B & Held-out backward prediction MSE & --- (predictor only) & Standalone bwd-only run (0--10k) & 1 & Validation windows & --- & --- \\
\S{}6.2 Reliability & 1,507-join replay \& 60-start forward-drift audit & Released DINO-WM (frozen) & PushT balanced (5k) & 1 (seed 0) & PushT 60 (60 starts) & 1.0 & Fixed 10 \\
Fig. 7C & Three-bundle training check & Released DINO-WM (frozen) & Main (5k) + 2 independent bwd-only (3k) & 3 & PushT 200 \& Fresh120 & 1.0 / 0.1 & Fixed 10 \\
Table C.3--C.4 & PushT allocation sweep \& CEM / shared-view controls (with primary $H_{\text{eff}}$ Moonwalk reference row in C.4) & Released DINO-WM (frozen; shared-view rows noted) & PushT / PointMaze / Wall & 1 (seed 0) & 600, 181 / 300, 100 & 1.0 (0.1 noted) & Fixed 10 / $H=5$ / $H_{\text{eff}}$ \\
Table C.5 & Exploratory external 50-task PushT check (Preplay suite) & Released DINO-WM (frozen) & PushT balanced (5k; retrained priors) & 1 (seed 0) & Preplay 50 (43 scenes, 1 seed) & 0.1 & $H_{\text{eff}} = \min(10, \text{rem})$ \\
\bottomrule
\end{tabularx}
\end{minipage}\par\vspace{6pt}

Note: Standalone backward-only MSE checkpoints (Figure 7B, seed 0) correspond to SHA-256 prefixes \texttt{a38c9dde} (step 0), \texttt{174db26a} (300), \texttt{7e19d188} (1,000), \texttt{0d3b134a} (3,000), and \texttt{85301d93} (10,000). The 13 solvable PushT 60 candidate-set fractions in \S{}6.2 (Poisson-binomial null) are \texttt{10/\hspace{0pt}23, 15/\hspace{0pt}44, 43/\hspace{0pt}43, 20/\hspace{0pt}27, 2/\hspace{0pt}24, 34/\hspace{0pt}35, 1/\hspace{0pt}15, 22/\hspace{0pt}22, 22/\hspace{0pt}29, 24/\hspace{0pt}36, 20/\hspace{0pt}29, 33/\hspace{0pt}41, 2/\hspace{0pt}15} (mean 59.16\%).

\newpage
\FloatBarrier\par\filbreak
\section{Implementation Details and Learned Controls}

\FloatBarrier\par\filbreak
\subsection{Exact Executed Definitions}

\par\vspace{6pt}\noindent\begin{minipage}{\textwidth}
\centering
\footnotesize
\renewcommand{\thetable}{B.1}
\captionof{table}{Exact executed definitions for all latent objects, priors, and evaluation criteria.}
\begin{tabularx}{\textwidth}{>{\raggedright\arraybackslash}p{0.23\textwidth} >{\raggedright\arraybackslash}X}
\toprule
Symbol / Object & Exact Executed Implementation Definition \\
\midrule
Frozen encoder $E(o_t)$ & Frozen DINOv2 ViT-S/14 over RGB frames resized internally by DINO-WM from $224 \times 224$ to $196 \times 196$ ($14 \times 14 = 196$ patches $\times 384$) + frozen proprioceptive linear encoder. \\
Tree root history & Start root $T_{\text{fwd}}$ and goal root $T_{\text{bwd}}$ begin with $h = 1$ frame ($z_0$ or $z_g$); subsequent expansions append frames up to FIFO window $H_{\text{hist}} = 3$ (PushT, PointMaze) or $H_{\text{hist}} = 1$ (Wall). \\
Shared descriptor $\Phi(z)$ & 128-d fixed-seed (seed 0) Gaussian Johnson--Lindenstrauss projection of flattened visual patches (scaled by $(P d_v \cdot 128)^{-1/2}$) concatenated with $\sqrt{\alpha_{\text{descriptor}} / d_p'}\, z^{\text{prop}}$ ($\dim = 128 + d_p'$). Across all $\alpha_{\text{cost}} \in \{0.0, 0.1, 1.0\}$ sweeps, $\alpha_{\text{descriptor}} = 1.0$ is held strictly fixed while only the terminal scoring weight $\alpha_{\text{cost}}$ varies. Shared across $T_{\text{fwd}}$ and $T_{\text{bwd}}$; used \textit{only} for nearest-neighbor lookup and target sampling. \\
Reference descriptors $\mathcal{R}$ & Up to 4 encoded frames sampled from each of 128 randomly chosen usable offline training trajectories (seed 0), used for exploratory RRT target sampling. \\
Backward predictor $g_\theta$ & Separate copy of the DINO-WM ViT predictor (20,123,004 trainable params) initialized from $f_\phi$, predicting $z_t$ from $(z_{t+1:t+h}, a_t)$. On PushT (Bundle 0), trained with balanced forward--backward MSE ($\frac{1}{2}\mathcal{L}_{\text{fwd}} + \frac{1}{2}\mathcal{L}_{\text{bwd}}$, 16+16 batch, 5,000 AdamW steps, lr $2\times 10^{-4}$); on PointMaze, Wall, and PushT Bundles 1--2, trained with backward-only MSE (3,000 steps). Released forward weights $f_\phi$ remain frozen during planning. \\
Action priors $\pi_{\text{fwd}}, \pi_{\text{bwd}}, \pi_{\text{gc}}$ & Conditional rectified-flow MLPs (width 512, 10 Euler steps). State priors $\pi_{\text{fwd}}, \pi_{\text{bwd}}$ condition on $(z, a_{\text{prev}})$ (3,196,340 params each, 10,000 steps). GC prior $\pi_{\text{gc}}(a_t \mid z_t, z_g, a_{t-1})$ (3,662,024 params) trained on subgoal offsets $\Delta \sim \mathcal{U}\{1,\dots,12\}$ (10k annealed endpoint: val loss 0.5308; 10k+10k annealed endpoint: val loss 0.50556 vs. 0.5853 for $\pi_{\text{fwd}}$; a 20k+20k continuation with a cosine restart settles at 0.50634, confirming validation plateau). \\
Baseline planners (RRT, KPIECE, iCEM) & Forward RRT \& KPIECE: our reimplementations of Gao et al. (2026) with 70\%/30\% search/polish split and depth cap $H_{\text{eff}}(r)$. KPIECE projects $\Phi(z)$ onto top-2 standardized PCs of $\mathcal{R}$, grid cell width 0.5, exterior-cell priority weighted by $1/\text{count}$ on 90\% ref slots (10\% goal bias identical to RRT). iCEM: $H = 5$ fixed, 5 iters, iteration 1 warm-started from matched prior ($\pi_{\text{fwd}}$ or $\pi_{\text{gc}}$), $N = \max(4, \lfloor B/25 \rfloor)$ samples, $K = \max(2, \lfloor B/125 \rfloor)$ elites ($\lfloor K/2 \rfloor$ + mean kept within round, no cross-round reuse), colored noise $\beta = 1.5$, std floor 0.05/0.02. \\
Action parameterizations (PushT, PointMaze, Wall) & Relative across all three environments: PushT uses relative 2D pusher displacements (PD acceleration control); PointMaze uses 2D MuJoCo motor force impulses ($\text{ctrlrange} = [-1, 1]$, gear 100); Wall uses relative 2D agent step displacements. \\
Physical success criteria (PushT, PointMaze, Wall) & \textbf{PushT:} 4-coordinate joint Euclidean error \texttt{(pusher\_\hspace{0pt}x, pusher\_\hspace{0pt}y, block\_\hspace{0pt}x, block\_\hspace{0pt}y)} $< 20\text{ px}$ AND block angular error $< 20^\circ$. \textbf{PointMaze:} 2D Euclidean distance $\lVert s^{\text{goal}}_{:2} - s^{\text{cur}}_{:2}\rVert_2 < 0.5$. \textbf{Wall:} 2D Euclidean distance $\lVert s^{\text{goal}}_{:2} - s^{\text{cur}}_{:2}\rVert_2 < 4.5$. \\
Fresh120 geometric controller & From a random valid PushT pose, steers the pusher toward the T-block for 10 macro blocks: unit direction $u$ when distance $> 45\text{ px}$, else $0.75 u + c\,u_\perp$ with $c \sim \mathcal{U}[-0.5, 0.5]$, speed $\sim \mathcal{U}[0.10, 0.22]$, exponential velocity smoothing $0.70/0.30$, Gaussian jitter $0.05$, clipped to $[-0.45, 0.45]$ (25-draw acceptance limit; 0/120 fallbacks). \\
Open-loop backward-chain replay & Given a depth-$d$ backward chain ending at $z_g$, a ridge pose probe decodes $\hat{s}_{-d}$ from $\hat{z}_{-d}$; the simulator resets to $\hat{s}_{-d}$ with zero velocities and replays the $d$ reversed action blocks open-loop; valid iff final state satisfies PushT success. \\
\bottomrule
\end{tabularx}
\end{minipage}\par\vspace{6pt}

\FloatBarrier\par\filbreak
\subsection{How Non-Backward Learned Controls Use the Goal}

\par\vspace{6pt}\noindent\begin{minipage}{\textwidth}
\centering
\footnotesize
\renewcommand{\thetable}{B.2}
\captionof{table}{Specification of all non-backward learned controls trained on the identical 17,685-episode PushT split.}
\begin{tabularx}{\textwidth}{>{\raggedright\arraybackslash}p{0.18\textwidth} >{\raggedright\arraybackslash}p{0.34\textwidth} >{\raggedright\arraybackslash}X}
\toprule
Control & Model Output \& Training & How It Is Used at Test Time ($B = 500$) \\
\midrule
\textbf{GC action prior ($\pi_{\text{gc}}$)} & One action block conditioned on $(z_t, z_g, a_{t-1})$; 3.66M params, 10k/20k steps. & Proposes child actions inside Forward RRT + GC, KPIECE + GC, CEM/iCEM + GC, and Moonwalk + GC. \\
\textbf{GC Finisher} & Up to 2 sequential blocks from $\pi_{\text{gc}}$ (20k ckpt). & Replaces Moonwalk's backward tree while keeping the identical state-only forward tree; rolls 2 closed-loop GC blocks from promising forward nodes. \\
\textbf{Direct Suffix ($\pi_{\text{dir}}$)} & Predicts 3 action blocks jointly from $(z_u, z_g)$; 4.14M params, 10k steps, val loss 0.5865. & Appends predicted 3-block suffixes directly to top forward nodes and scores/polishes via frozen $f_\phi$ with zero backward ViT. \\
\textbf{Cost-to-Go ($V_\psi$)} & Temporal-distance critic (3.55M ResMLP, smooth L1 on $\Delta \in \{1..15\}$ + 20\% cross-episode negatives; val $\rho = 0.845$ PushT, 0.608 Wall, 0.688 PointMaze). & Replaces terminal L2 MSE inside Forward RRT + GC (Table 2) to rank candidate states. \\
\textbf{GC Policy} & Direct execution of $\pi_{\text{gc}}$ (20k ckpt). & 0 predictor calls; re-encodes after every block (closed-loop) or every 5 blocks (open-loop). \\
\bottomrule
\end{tabularx}
\end{minipage}\par\vspace{6pt}

\FloatBarrier\par\filbreak
\subsection{Resource and Idle-GPU Runtime Accounting}

\par\vspace{6pt}\noindent\begin{minipage}{\textwidth}
\centering
\footnotesize\setlength{\tabcolsep}{5pt}
\renewcommand{\thetable}{B.3}
\captionof{table}{Resource and same-hardware idle-GPU runtime accounting across all evaluated planner families on PushT 200 (17,685 offline training episodes for all auxiliary networks; mean $\pm$ SD over 20 sequential rounds per arm on one idle A100-SXM4-80GB, zero contention).}
\begin{adjustbox}{max width=\textwidth}
\begin{tabular}{lccccc}
\toprule
Planner Family (PushT 200, $B = 500$) & Forward WM & Auxiliary Trainable Params & Actual Calls / Rd & Prior Evals / Rd & Idle A100 Time (s/rd) \\
\midrule
GC Policy (Closed-Loop) & None & 3.66M ($\pi_{\text{gc}}$) & 0.0 & 5.0 & 0.07 \\
CEM / iCEM ($H=5$, $20 \times 5$, 4 elites) & Frozen & 3.20M / 3.66M & 500.0 & 100.0 & 1.17 $\pm$ 0.01 \\
KPIECE ($d=10$, State / GC) & Frozen & 3.20M / 3.66M & 497.0 & 350.0 & 1.31 $\pm$ 0.07 \\
Forward RRT ($d=10$, State / GC) & Frozen & 3.20M / 3.66M & 496.5--497.4 & 350.0 & 1.34--1.35 $\pm$ 0.06 \\
Cost-to-Go + Forward RRT ($V_\psi$) & Frozen & 6.75M / 7.22M & 496.7 & 350.0 & 1.32 $\pm$ 0.07 \\
GC Finisher + Forward RRT & Frozen & 6.86M ($\pi_{\text{fwd}}+\pi_{\text{gc}}$) & 496.0 & 350.0 & 1.32 $\pm$ 0.06 \\
Direct Suffix + Forward RRT & Frozen & 7.34M ($\pi_{\text{fwd}}+\pi_{\text{dir}}$) & 496.0 & 276.0 & 1.34 $\pm$ 0.04 \\
\textbf{Moonwalk (State Prior)} & Frozen & \textbf{26.52M} (3.20+3.20+20.12M) & 496.3 & 298.0 & \textbf{1.25 $\pm$ 0.05} \\
\textbf{Moonwalk + GC} & Frozen & 26.98M (3.66+3.20+20.12M) & 496.3 & 298.0 & 1.27 $\pm$ 0.03 \\
\bottomrule
\end{tabular}
\end{adjustbox}
\end{minipage}\par\vspace{6pt}

\newpage
\FloatBarrier\par\filbreak
\section{Extended Ablation Tables}

\FloatBarrier\par\filbreak
\subsection{\texorpdfstring{Tuned-Cost ($\alpha = 0.1$) Multi-Planner Comparison at $B = 500$ (Fixed-10)}{Tuned-Cost (alpha = 0.1) Multi-Planner Comparison at B = 500 (Fixed-10)}}

\par\vspace{6pt}\noindent\begin{minipage}{\textwidth}
\centering
\footnotesize\setlength{\tabcolsep}{5pt}
\renewcommand{\thetable}{C.1}
\captionof{table}{Tuned-cost ($\alpha = 0.1$) multi-planner comparison at $B = 500$ under the archived Fixed-10 protocol; R1 columns report Round-1 physical success rate (5 executed macro blocks). Under the unified finite-horizon protocol (Table 1B), Moonwalk + GC and Moonwalk reach 42.7\% and 42.0\% on PushT 200 and 77.8\% and 76.9\% on Fresh120; for 5-block iCEM + GC (whose horizon rule $\min(5, \text{rem}) \equiv 5$ is invariant), the Fixed-10 (33.7\%, 202/600) and primary (34.0\%, 204/600) runs agree on 600/600 Round-1 outcomes and 590/600 4-round outcomes (10 later-round divergences across separate CUDA runs, net +2). At visual-only $\alpha = 0.0$ ($n = 364$: 182 PushT 200 cases $\times$ 2 seeds from an early-stopped visual-only sweep), Moonwalk + GC reaches 43.4\% [37.0, 50.0] vs. 41.5\% Moonwalk and 40.4\% Forward RRT + GC ($\Delta = +3.0$ pp [-2.2, +8.3], raw $p = 0.307$).}
\begin{adjustbox}{max width=\textwidth}
\begin{tabular}{lcccc}
\toprule
Planner Arm ($\alpha = 0.1, B = 500$, GC-20k) & PushT 200 ($n=600, G=181$) & PushT 200 R1 & \textbf{Fresh120 ($n=360, G=120$)} & Fresh120 R1 \\
\midrule
\textbf{Moonwalk + GC} ($\alpha = 0.1$) & \textbf{42.0\%} \texttt{[35.9, 48.5]} (252/600) & 11.5\% & \textbf{77.5\%} \texttt{[71.7, 83.1]} (279/360) & 33.1\% \\
\textbf{Moonwalk} (State Prior, $\alpha = 0.1$) & 41.2\% \texttt{[35.2, 47.5]} (247/600) & 8.5\% & \textbf{76.7\%} \texttt{[71.1, 81.9]} (276/360) & \textbf{39.2\%} \\
KPIECE + GC ($\alpha = 0.1$) & \textbf{42.2\%} \texttt{[36.1, 48.4]} (253/600) & 10.3\% & 59.4\% \texttt{[52.8, 66.1]} (-18.1 pp) & 24.7\% \\
Forward RRT + GC ($\alpha = 0.1$) & 40.7\% \texttt{[34.3, 47.3]} (244/600) & 11.5\% & 62.2\% \texttt{[55.6, 68.9]} (-15.3 pp, $p=0.000025$) & 25.3\% \\
iCEM + GC ($\alpha = 0.1$) & 33.7\% \texttt{[28.3, 39.3]} (-8.3 pp, $p=0.00032$) & 11.2\% & 58.6\% \texttt{[51.4, 65.6]} (-18.9 pp, $p=0.000025$) & 34.2\% \\
CEM + GC ($\alpha = 0.1$) & 33.3\% \texttt{[27.4, 39.7]} (-8.7 pp, $p=0.00142$) & \textbf{12.0\%} & 59.4\% \texttt{[52.2, 66.4]} (-18.1 pp) & 36.7\% \\
\bottomrule
\end{tabular}
\end{adjustbox}
\end{minipage}\par\vspace{6pt}

\FloatBarrier\par\filbreak
\subsection{Backward Depth Cap and Terminal-Cost Weight Sweeps}

\par\vspace{6pt}\noindent\begin{minipage}{\textwidth}
\centering
\footnotesize\setlength{\tabcolsep}{5pt}
\renewcommand{\thetable}{C.2}
\captionof{table}{Backward depth cap sweep ($D_{\text{bwd}} \in \{1, 2, 3, 5\}$) and state-prior terminal-cost sweep ($\alpha \in \{0.0, 0.1, 1.0\}$) across all 200 PushT 200 cases (seeds 0--1, $n = 400$/arm, $G = 181$).}
\begin{adjustbox}{max width=\textwidth}
\begin{tabular}{lcccc}
\toprule
Control Axis \& Arm (PushT 200, $n = 400, G = 181$) & Solved / 400 & 4-Rd Success [95\% CI] & Paired Contrast (Moonwalk - Comp) & Raw $p$ / Holm $p$ \\
\midrule
\textbf{Depth Cap:} Moonwalk ($D_{\text{bwd}} = 1$) & 131 / 400 & 32.8\% [26.9, 38.9] & --- & --- \\
\textbf{Depth Cap:} Moonwalk ($D_{\text{bwd}} = 2$) & 152 / 400 & 38.0\% [32.1, 44.1] & +5.2 pp vs. $D_{\text{bwd}} = 1$ & --- \\
\textbf{Depth Cap:} Moonwalk ($D_{\text{bwd}} = 3$) & \textbf{166 / 400} & \textbf{41.5\% [35.5, 47.8]} & \textbf{+8.8 pp [+5.0, +12.6]} & 0.00005 / \textbf{0.0006} \\
\textbf{Depth Cap:} Moonwalk ($D_{\text{bwd}} = 5$) & 164 / 400 & 41.0\% [34.6, 47.8] & +8.2 pp vs. $D_{\text{bwd}} = 1$ & --- \\
\textbf{Cost Weight $\alpha = 0.0$:} Fwd RRT vs. Moonwalk & 134 vs. \textbf{160} & 33.5\% vs. \textbf{40.0\%} & \textbf{+6.5 pp [+1.6, +11.4]} & 0.013 / 0.080 \\
\textbf{Cost Weight $\alpha = 0.1$:} Fwd RRT vs. Moonwalk & 137 vs. \textbf{162} & 34.2\% vs. \textbf{40.5\%} & \textbf{+6.2 pp [+1.3, +11.1]} & 0.020 / 0.080 \\
\textbf{Cost Weight $\alpha = 1.0$:} Fwd RRT vs. Moonwalk & 106 vs. \textbf{164} & 26.5\% vs. \textbf{41.0\%} & \textbf{+14.5 pp} & --- \\
\bottomrule
\end{tabular}
\end{adjustbox}
\end{minipage}\par\vspace{6pt}

\FloatBarrier\par\filbreak
\subsection{Call-Budget Allocation Sensitivity on PushT 200}

\par\vspace{6pt}\noindent\begin{minipage}{\textwidth}
\centering
\footnotesize\setlength{\tabcolsep}{5pt}
\renewcommand{\thetable}{C.3}
\captionof{table}{Call-budget split sensitivity at fixed $B = 500$ (150 polish calls held fixed; state-conditioned prior, $\alpha = 1.0$, Apple MPS). On the same hardware, Moonwalk (39.3\%) exceeds released-model Forward RRT capped at depth 5 (24.5\%) by +14.8 pp [+10.4, +19.4].}
\begin{adjustbox}{max width=\textwidth}
\begin{tabular}{lcccc}
\toprule
Forward Calls & Backward Calls & Verification Cap & Joins Checked / Rd & Solved ($n = 600, G = 181$, Apple M5 Pro) \\
\midrule
193 (ref.) & 105 & 52 & 26.5 & 236/600 (39.3\%) \\
248 & 50 & 52 & 36.9 & 211/600 (35.2\%) \\
123 & 175 & 52 & 21.9 & 229/600 (38.2\%) \\
219 & 105 & 26 & 13.0 & 240/600 (40.0\%) \\
167 & 105 & 78 & 39.1 & 232/600 (38.7\%) \\
\bottomrule
\end{tabular}
\end{adjustbox}
\end{minipage}\par\vspace{6pt}

\FloatBarrier\par\filbreak
\subsection{Additional Shooting (CEM) and Shared-Predictor Controls Across Environments}

\par\vspace{6pt}\noindent\begin{minipage}{\textwidth}
\centering
\footnotesize\setlength{\tabcolsep}{5pt}
\renewcommand{\thetable}{C.4}
\captionof{table}{Cross-environment shooting (CEM) and shared-forward-view controls (600 trials per PushT cell at $\alpha = 1.0$ unless noted, 300 per navigation cell). A dagger ($^\dagger$) marks CUDA runs; unmarked cells ran on Apple M5 Pro (MPS). The shared-forward-view rows query exploratory bidirectional auxiliary checkpoints rather than the backward-only navigation checkpoints used in Table 1A, showing that keeping the released forward predictor $f_\phi$ frozen avoids substantial degradation in CEM and navigation (on PushT, shared-view RRT at 26.3\% matches released RRT at 26.7\%). Because CEM ($H=5$) already plans 5 blocks per round, its horizon rule $\min(5, \text{rem}) \equiv 5$ is unchanged under the finite-horizon protocol.}
\begin{adjustbox}{max width=\textwidth}
\begin{tabular}{lccccc}
\toprule
Planner and Predictor & PushT 500 & PointMaze 256 & PointMaze 500 & Wall 256 & Wall 500 \\
\midrule
\textbf{Moonwalk} & 42.0\%$^\dagger$ ($\alpha=0.1$) / 41.0\%$^\dagger$ ($\alpha=1.0$) & \textbf{94.3\%$^\dagger$} & \textbf{99.7\%$^\dagger$} & \textbf{90.7\%$^\dagger$} & \textbf{98.0\%$^\dagger$} \\
RRT $\cdot$ $D=5$ $\cdot$ released & 24.5\% & 84.7\% & 91.7\% & 86.0\% & 94.0\% \\
CEM $\cdot$ $H=5$ $\cdot$ state prior $\cdot$ released & 19.8\%$^\dagger$ & 76.3\% & 83.0\% & 67.7\% & 81.7\% \\
CEM $\cdot$ $H=5$ $\cdot$ Gaussian $\cdot$ released & 16.0\%$^\dagger$ & 73.0\%$^\dagger$ & 81.7\%$^\dagger$ & 61.0\%$^\dagger$ & 73.7\%$^\dagger$ \\
CEM $\cdot$ $H=10$ $\cdot$ state prior $\cdot$ released & 1.7\% & 45.0\% & 45.7\% & 7.3\% & 10.3\% \\
RRT $\cdot$ $D=10$ $\cdot$ shared fwd view & 26.3\% & 36.3\% & 40.3\% & 0.0\% & 0.0\% \\
CEM $\cdot$ $H=5$ $\cdot$ shared fwd view & 13.3\%$^\dagger$ & 43.7\% & 48.3\% & 0.0\% & 0.0\% \\
\bottomrule
\end{tabular}
\end{adjustbox}
\end{minipage}

\subsection{External 50-Task PushT Check (Preplay Suite)}

As an exploratory external-benchmark check outside our own PushT 200 and Fresh120 cohorts, we evaluated Moonwalk + GC and Forward RRT + GC on the 50 hard PushT tasks introduced by concurrent work Preplay (Jin et al., 2026), alongside a local reconstruction of Preplay. Because those 50 tasks are clustered across 43 starting scenes (each recorded 101 times), we excluded all 4,343 recordings from those scenes when retraining Moonwalk's two action priors, selecting Moonwalk's reference set $\mathcal{R}$, and building Preplay's transition graph; the released pretrained DINO-WM forward model and our existing PushT backward predictor $g_\theta$ retained their original training histories (so this check is scene-held-out for the priors, reference set, and Preplay graph, not for $f_\phi$ or $g_\theta$). Each planner ran for up to 4 MPC rounds of up to 25 sub-steps (1 seed), with physical success checked at every round boundary.

\par\vspace{6pt}\noindent\begin{minipage}{\textwidth}
\centering
\footnotesize\setlength{\tabcolsep}{5pt}
\renewcommand{\thetable}{C.5}
\captionof{table}{Exploratory external check on Preplay's 50 PushT tasks (43 scenes, 1 seed; scene-held-out for priors, $\mathcal{R}$, and Preplay's graph, while $f_\phi$ and $g_\theta$ retain original training histories; the 95\% CI resamples the 50 individual tasks). The cleanest controlled comparison is Moonwalk + GC (19/50) vs. Forward RRT + GC (12/50) under the identical frozen forward model, retrained goal-conditioned prior, and 500-call cap, though at $n = 50$ the 95\% interval (0 to +28 pp) still permits a tie. Because the Preplay authors' original transition graph was unavailable, Reconstructed Preplay uses their released solver over a custom graph built from 1,200 scene-held-out videos (\textasciitilde{}480,000 offline predictions) on a different underlying world model and compute profile; accordingly, that row is not directly comparable to Moonwalk.}
\begin{adjustbox}{max width=\textwidth}
\begin{tabular}{lcccc}
\toprule
Planner (Preplay 50 PushT Tasks, 1 seed, 43 scenes) & Solved & Success & Online Calls / Rd & Paired Contrast (\texttt{Moonwalk - Comp}) \\
\midrule
\textbf{Moonwalk + GC} & \textbf{19 / 50} & \textbf{38.0\%} & 497 & --- \\
Forward RRT + GC (same model \& priors) & 12 / 50 & 24.0\% & $\le 500$ & \texttt{+14.0} pp \texttt{[0, +28]} \\
Reconstructed Preplay \textit{(non-comparable local ref.)} & 10 / 50 & 20.0\% & 46 (+ \textasciitilde{}480k offline graph) & --- \textit{(non-comparable)} \\
\bottomrule
\end{tabular}
\end{adjustbox}
\end{minipage}\par\vspace{6pt}

%% file: sections/references.tex
\section*{References}

{\small\setlength{\parskip}{3pt}
\noindent\hangindent=1.5em\hangafter=1 Dillenburg, J. F., \& Nelson, P. C. (1994). Perimeter Search. \textit{Artificial Intelligence}, 65(1), 165--178.\par
\noindent\hangindent=1.5em\hangafter=1 Edwards, A. D., Downs, L., \& Davidson, J. C. (2018). Forward-Backward Reinforcement Learning. \textit{arXiv:1803.10227}.\par
\noindent\hangindent=1.5em\hangafter=1 Florensa, C., Held, D., Wulfmeier, M., Zhang, M., \& Abbeel, P. (2017). Reverse Curriculum Generation for Reinforcement Learning. \textit{CoRL 2017}.\par
\noindent\hangindent=1.5em\hangafter=1 Gao, Y., Yang, H., \& Kingston, Z. (2026). Sampling-based Kinodynamic Planning with World Models. \textit{arXiv:2610.12910}.\par
\noindent\hangindent=1.5em\hangafter=1 Goyal, A., Brakel, P., Fedus, W., Singhal, S., Lillicrap, T., Levine, S., Larochelle, H., \& Bengio, Y. (2019). Recall Traces: Backtracking Models for Efficient Reinforcement Learning. \textit{ICLR 2019}.\par
\noindent\hangindent=1.5em\hangafter=1 Hafner, D., Lillicrap, T., Fischer, I., Villegas, R., Ha, D., Lee, H., \& Davidson, J. (2019). Learning Latent Dynamics for Planning from Pixels (PlaNet). \textit{ICML 2019}.\par
\noindent\hangindent=1.5em\hangafter=1 Hafner, D., Lillicrap, T., Ba, J., \& Norouzi, M. (2020). Dream to Control: Learning Behaviors by Latent Imagination (Dreamer). \textit{ICLR 2020}.\par
\noindent\hangindent=1.5em\hangafter=1 Hansen, N., Su, H., \& Wang, X. (2024). TD-MPC2: Scalable, Robust World Models for Continuous Control. \textit{ICLR 2024}.\par
\noindent\hangindent=1.5em\hangafter=1 H\"oftmann, M., Robine, J., \& Harmeling, S. (2023). Backward Learning for Goal-Conditioned Policies. \textit{arXiv:2312.05044}.\par
\noindent\hangindent=1.5em\hangafter=1 Janner, M., Du, Y., Tenenbaum, J. B., \& Levine, S. (2022). Planning with Diffusion for Flexible Behavior Synthesis (Diffuser). \textit{ICML 2022}.\par
\noindent\hangindent=1.5em\hangafter=1 Jin, Z., Li, S., Qin, Y., Cao, D., \& Zhao, Y. (2026). Don't Shoot from One End: A Preplay Planner for Frozen JEPA World Models. \textit{arXiv:2612.21260}.\par
\noindent\hangindent=1.5em\hangafter=1 Khorrambakht, R., Ortiz-Haro, J., Amigo, J., Mostafa, O., Dugas, D., Meier, F., \& Righetti, L. (2025). WorldPlanner: Monte Carlo Tree Search and MPC with Action-Conditioned Visual World Models. \textit{arXiv:2511.03077}.\par
\noindent\hangindent=1.5em\hangafter=1 Kuffner, J. J., \& LaValle, S. M. (2000). RRT-Connect: An Efficient Approach to Single-Query Path Planning. \textit{ICRA 2000}.\par
\noindent\hangindent=1.5em\hangafter=1 Lai, H., Shen, J., Zhang, W., \& Yu, Y. (2020). Bidirectional Model-based Policy Optimization. \textit{ICML 2020}.\par
\noindent\hangindent=1.5em\hangafter=1 LaValle, S. M., \& Kuffner, J. J. (2001). Randomized Kinodynamic Planning. \textit{International Journal of Robotics Research}, 20(5), 378--400.\par
\noindent\hangindent=1.5em\hangafter=1 Liu, D., Niu, H., Wang, Z., Zheng, J., Zheng, Y., Ou, Z., Hu, J., Li, J., \& Zhan, X. (2025). Efficient Robotic Policy Learning via Latent Space Backward Planning. \textit{arXiv:2505.06861}.\par
\noindent\hangindent=1.5em\hangafter=1 Liu, X., Gong, C., \& Liu, Q. (2023). Flow Straight and Fast: Learning to Generate and Transfer Data with Rectified Flow. \textit{ICLR 2023}.\par
\noindent\hangindent=1.5em\hangafter=1 Nayak, S., \& Otte, M. W. (2022). Bidirectional Sampling-Based Motion Planning Without Two-Point Boundary Value Solution. \textit{IEEE Transactions on Robotics}, 38(6), 3636--3654.\par
\noindent\hangindent=1.5em\hangafter=1 Oquab, M., Darcet, T., Moutakanni, T., Vo, H., Szafraniec, M., Khalidov, V., et al. (2024). DINOv2: Learning Robust Visual Features without Supervision. \textit{Transactions on Machine Learning Research (TMLR)}.\par
\noindent\hangindent=1.5em\hangafter=1 Park, S., Ghosh, D., Eysenbach, B., \& Levine, S. (2023). HIQL: Offline Goal-Conditioned RL with Latent States as Actions. \textit{NeurIPS 2023}.\par
\noindent\hangindent=1.5em\hangafter=1 Pinneri, C., Sawant, S., Blaes, S., Achterhold, J., Stueckler, J., Rol\'{\i}nek, M., \& Martius, G. (2020). Sample-efficient Cross-Entropy Method for Real-time Planning (iCEM). \textit{CoRL 2020}.\par
\noindent\hangindent=1.5em\hangafter=1 Qureshi, A. H., Miao, Y., Simeonov, A., \& Yip, M. C. (2021). Motion Planning Networks: Bridging the Gap Between Learning-based and Classical Motion Planners. \textit{IEEE Transactions on Robotics}, 37(1), 48--66.\par
\noindent\hangindent=1.5em\hangafter=1 Schrittwieser, J., Antonoglou, I., Hubert, T., Simonyan, K., Sifre, L., Schmitt, S., et al. (2020). Mastering Atari, Go, Chess and Shogi by Planning with a Learned Model (MuZero). \textit{Nature}, 588, 604--609.\par
\noindent\hangindent=1.5em\hangafter=1 \c{S}ucan, I. A., \& Kavraki, L. E. (2009). Kinodynamic Motion Planning by Interior-Exterior Cell Exploration (KPIECE). \textit{WAFR 2008 / STAR}.\par
\noindent\hangindent=1.5em\hangafter=1 Sun, J., Geng, Q., Du, J., et al. (2026). INTACT: Isomorphic Intent-to-Action Learning for Search-Free World Models. \textit{arXiv:2607.26056}.\par
\noindent\hangindent=1.5em\hangafter=1 Wang, J., Li, W., Jiang, H., Zhu, G., Li, S., \& Zhang, C. (2021). Offline Reinforcement Learning with Reverse Model-Based Imagination. \textit{NeurIPS 2021}.\par
\noindent\hangindent=1.5em\hangafter=1 Williams, G., Aldrich, A., \& Theodorou, E. A. (2017). Model Predictive Path Integral Control: From Theory to Parallel Computation (MPPI). \textit{Journal of Guidance, Control, and Dynamics}, 40(2), 344--357.\par
\noindent\hangindent=1.5em\hangafter=1 Zhao, Y., Liu, H., Wang, R., Yang, B., Xu, M., Yang, F., Ling, B. W.-K., \& Zang, Z. (2026). Forward Proposals, Backward Anchors: Bidirectional Planning in Hierarchical World Models. \textit{arXiv:2612.19224}.\par
\noindent\hangindent=1.5em\hangafter=1 Zhou, G., Pan, H., LeCun, Y., \& Pinto, L. (2025). DINO-WM: World Models on Pre-trained Visual Features Enable Zero-shot Planning. \textit{ICML 2025}.\par
}